\documentclass[twoside,11pt]{article}
\usepackage[preprint,abbrvbib]{jmlr2e}
\usepackage{booktabs,multirow,nicefrac,microtype}
\usepackage[x11names]{xcolor}
\usepackage{algorithm,algpseudocode}
\usepackage{mathtools}
\usepackage[format=hang]{caption}
\usepackage{subcaption}
\usepackage{placeins}

\newcommand{\trace}{\operatorname{tr}}
\newcommand{\deff}{d_{\mathrm{eff}}}
\newtheorem{assumption}[theorem]{Assumption}

\ShortHeadings{GaNsZO for Memory-Efficient LLM Fine-Tuning}{Yang, Wu, Yue, Yuan and Lin}
\hypersetup{
  pdftitle={GaNsZO: Gauss-Newton Step-sized Zeroth-Order Optimization for Memory-Efficient LLM Fine-Tuning},
  pdfauthor={Xuanlin Yang, Zhoutong Wu, Pengyun Yue, Kun Yuan and Zhouchen Lin}
}
\firstpageno{1}
\begin{document}

\title{GaNsZO: Gauss-Newton Step-sized Zeroth-Order Optimization for Memory-Efficient LLM Fine-Tuning}
\newcommand{\affmark}[1]{\kern.08em\textsuperscript{\mdseries #1}\kern.06em}
\author{%
  \name Xuanlin Yang\affmark{1,2}\footnotemark[1] \email xuanlinyang@stu.pku.edu.cn\\[0.25pt]
  \name Zhoutong Wu\affmark{3}\footnotemark[1] \email ztwu@stu.pku.edu.cn\\[0.25pt]
  \name Pengyun Yue\affmark{1} \email yuepy@pku.edu.cn\\[0.25pt]
  \name Kun Yuan\affmark{3}\footnotemark[2] \email kunyuan@pku.edu.cn\\[0.25pt]
  \name Zhouchen Lin\affmark{1,4}\footnotemark[2] \email ZLIN@pku.edu.cn
  \AND
  \addr \textsuperscript{\textup{1}}\enspace School of Intelligence Science and Technology, Peking University\\
  \addr \textsuperscript{\textup{2}}\enspace Zhongguancun Academy\\
  \addr \textsuperscript{\textup{3}}\enspace Academy for Advanced Interdisciplinary Studies, Peking University\\
  \addr \textsuperscript{\textup{4}}\enspace State Key Lab of General Artificial Intelligence}
\maketitle
\thispagestyle{empty}
\begingroup
  \renewcommand{\thefootnote}{\fnsymbol{footnote}}
  \footnotetext[1]{Xuanlin Yang and Zhoutong Wu contributed equally to this work and share first authorship.}
  \footnotetext[2]{Kun Yuan and Zhouchen Lin are the corresponding authors.\\
    \textit{Peking University, 5 Yiheyuan Road, Haidian District, Beijing 100871, China.}}
\endgroup

\begin{abstract}%
Zeroth-order fine-tuning avoids backpropagation through the transformer. HiZOO estimates diagonal curvature using three loss evaluations per update and stores one estimate per parameter. Under strong smoothing, most estimates in the layers we study remain near initialization. We introduce GaNsZO, which adapts the stepsize using a single curvature scalar. GaNsZO estimates the slope and Gauss-Newton curvature along a random direction from the same hidden-state difference obtained in two forward passes. Only the output head and loss require differentiation. We bound the effect of sharing a mini-batch between the two estimates. On a fixed-dimensional quadratic with eigenvalues $1,\ldots,1,\kappa$ and exact derivatives along Gaussian directions, GaNsZO halves the expected loss gap in $O(\sqrt{\kappa})$ steps when the weight $\alpha$ on the current curvature estimate satisfies $1-\alpha=O(1/\kappa)$. The best fixed stepsize requires $\Theta(\kappa)$ steps in the worst case. GaNsZO improves mean scores over MeZO and the corresponding HiZOO baseline on OPT and Llama. Across ten OPT-1.3B tasks, its estimated geometric mean speedup over HiZOO in reaching MeZO's final smoothed training loss is $5.95\times$. On MultiRC, where inputs are longest and hidden states require the most memory on average, GaNsZO uses 21.9~GiB of peak GPU memory to fine-tune Llama-3.1-8B, 43\% less than HiZOO.

\end{abstract}

\begin{keywords}
  zeroth-order optimization, Gauss-Newton approximation, large language models,
  memory-efficient fine-tuning, directional curvature
\end{keywords}

\section{Introduction}
\label{sec:introduction}
Fine-tuning large language models (LLMs) adapts them to downstream tasks \citep{raffel2020exploring}. First-order optimizers such as Adam and AdamW \citep{DBLP:journals/corr/KingmaB14,DBLP:conf/iclr/LoshchilovH19} require memory for backpropagation and optimizer states. This cost has motivated parameter- and memory-efficient methods \citep{DBLP:conf/iclr/HuSWALWWC22,ding2023parameter,DBLP:conf/icml/Zhao0CWAT24}. MeZO \citep{malladi2023fine} uses zeroth-order (ZO) optimization \citep{nesterov2017random} to estimate a directional derivative from two forward passes, bringing memory use close to that of inference.

The gradient estimates in ZO optimization can be noisy, especially in high dimensions. HiZOO \citep{DBLP:conf/iclr/ZhaoDYD0T25} preconditions the update with a diagonal Hessian estimate. This estimate requires three loss evaluations and one additional value per parameter. Noisy curvature estimates can make training sensitive to smoothing and clipping \citep{zhao2025helene, DBLP:conf/iclr/Liu0HL024}.

We examine the diagonal Hessian estimates that HiZOO uses during fine-tuning. In the layers we study, a few diagonal entries are much larger in magnitude than the rest, while the estimates concentrate near their common initialization under strong exponential moving average (EMA) smoothing. This observation leads us to ask how much we can gain by adjusting only the length of the update along the sampled direction.

We introduce the \textbf{Ga}uss-\textbf{N}ewton \textbf{s}tepsized \textbf{Z}eroth-\textbf{O}rder optimizer (GaNsZO).
\begin{enumerate}
    \item GaNsZO estimates a slope and a Gauss-Newton curvature from the same change in the last hidden state. It uses two forward passes and a Hessian-vector product through the output head and loss, avoiding backpropagation through the transformer.
    \item We bound the effect of sharing the mini-batch and characterize the role of a trainable output head. On quadratics, we show how the spectrum and EMA weight govern the benefit of matching the stepsize to the sampled direction.
    \item GaNsZO improves mean task scores over MeZO and the corresponding HiZOO baseline on OPT and Llama. For a common loss threshold per task, we estimate geometric mean speedups of $5.95\times$ over HiZOO on ten OPT-1.3B tasks and $4.49\times$ over HiZOO-L on eight Llama-3.1-8B tasks. Cosine decay further raises GaNsZO's mean OPT-1.3B score from 63.9 to 64.7 (Section~\ref{subsec:ablation}).
\end{enumerate}

\section{Related Work}
\label{sec: related works}

\paragraph{Fine-tuning LLMs.}
Parameter-efficient fine-tuning (PEFT) limits the number of trainable parameters through adapters \citep{houlsby2019parameter}, low-rank updates \citep{DBLP:conf/iclr/HuSWALWWC22}, or prompt and prefix tuning \citep{DBLP:conf/emnlp/LesterAC21,DBLP:conf/acl/LiL20}. Low-rank optimizers reduce the memory cost of full fine-tuning by projecting gradients into a smaller space \citep{DBLP:conf/icml/Zhao0CWAT24,DBLP:conf/icml/HeLHC025}. GaNsZO applies to both full fine-tuning and PEFT.

\paragraph{Zeroth-Order Optimization.}
ZO methods use function evaluations in settings ranging from adversarial attacks \citep{chen2017zoo,ilyas2018black} to automated machine learning \citep{wang2022zarts} and reinforcement learning \citep{vemula2019contrasting}. MeZO and its variants use random directions for LLM fine-tuning \citep{malladi2023fine,jiang2024zo,DBLP:conf/icml/GautamPZRH24}. HiZOO, block-coordinate HiZOO and HELENE use curvature information to scale updates \citep{DBLP:conf/iclr/ZhaoDYD0T25,yu2025memory,zhao2025helene}.
LOREN \citep{DBLP:conf/aaai/SeungLK26} learns low-rank covariance factors from scalar losses, using six evaluations per update. PseuZO \citep{yuepseuzo} and GaNsZO both use two forward passes to estimate a directional derivative from an output difference. PseuZO averages Jacobian estimates over a sliding window of seeds and output differences. In GaNsZO, the same hidden-state difference yields the slope through the outer gradient and the Gauss-Newton curvature through a quadratic form in the outer Hessian, with no additional transformer pass.

\paragraph{Second-Order Ideas for Training Neural Networks.}
Practical approximations to second-order updates include Kronecker factors \citep{martens2015optimizing,DBLP:conf/iclr/ZhangSL23} and diagonal estimates \citep{yao2021adahessian,DBLP:conf/iclr/Jahani0SRMT22,DBLP:conf/iclr/Liu0HL024}. Curvature also informs the choice of stepsize along a given direction \citep{schaul2013no,yehudai2023locally}.
Random pursuit \citep{stich2013pursuit} minimizes the loss along a sampled direction. Randomized subspace Newton methods \citep{gower2019rsn,berglund2022zeroth} use a quadratic model in a random subspace. Our analysis of a one-dimensional model quantifies how retaining past curvatures affects the rate and compares matched stepsizes with an independent replay of the same stepsize process.

\section{Motivation and Analysis}

We first describe how MeZO and HiZOO form their updates, then compare the estimated and observed diagonal curvatures during fine-tuning.

\begin{figure*}[t]
  \centering

  \begin{subfigure}[t]{0.32\textwidth}
    \centering
    \includegraphics[width=\textwidth]{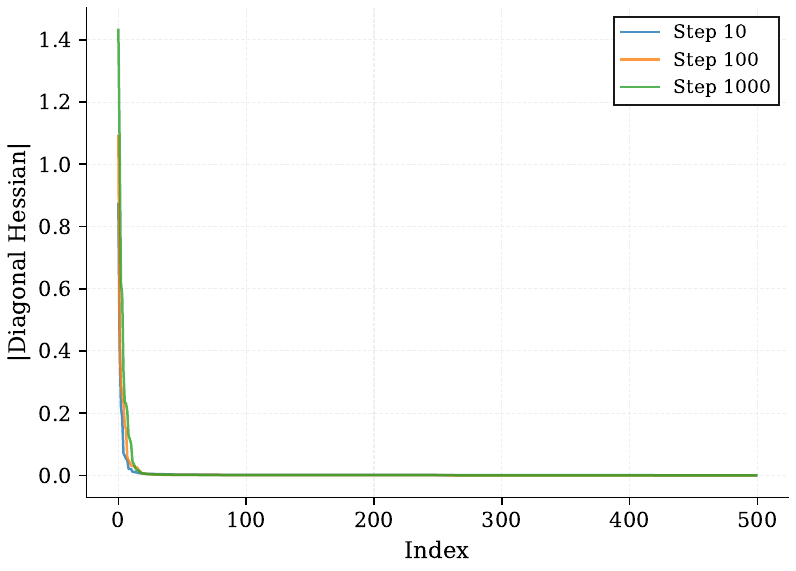}
    \caption{Top-500 sorted absolute diagonal Hessian values across training steps.}
    \label{fig:gt diagonal hessian}
  \end{subfigure}
  \hfill
  \begin{subfigure}[t]{0.32\textwidth}
    \centering
    \includegraphics[width=\textwidth]{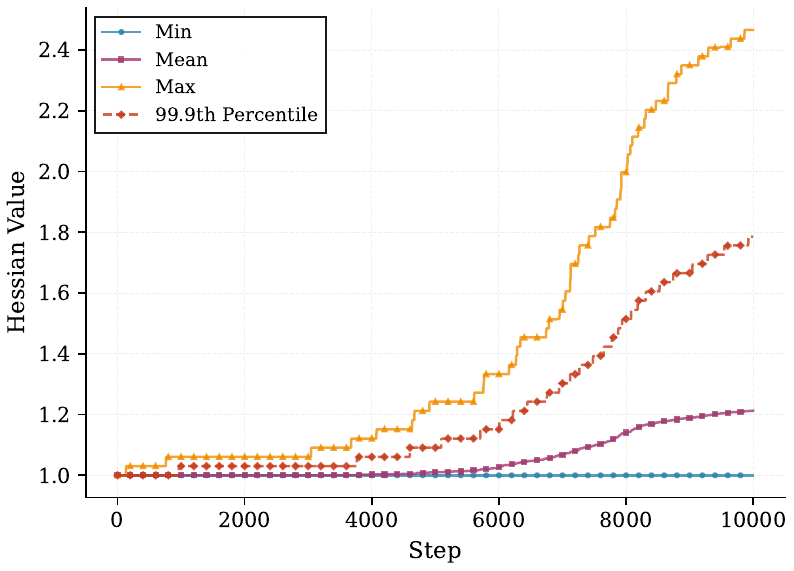}
    \caption{$\alpha_{\mathrm{HiZOO}}=10^{-8}$.}
    \label{fig:1e-8}
  \end{subfigure}
  \hfill
  \begin{subfigure}[t]{0.32\textwidth}
    \centering
    \includegraphics[width=\textwidth]{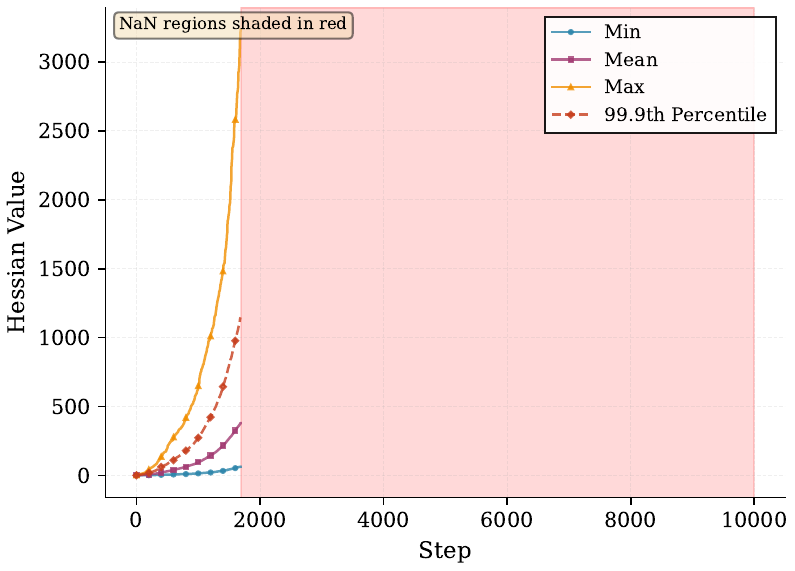}
    \caption{$\alpha_{\mathrm{HiZOO}}=10^{-6}$.}
    \label{fig:1e-6}
  \end{subfigure}

  \caption{Top-500 sorted absolute diagonal Hessian values and HiZOO estimator statistics for the 5th-layer self-attention $W_Q$ in OPT-1.3B on the CB task. (a) Ground-truth top-500 $|\mathrm{diag}(\nabla^2 L)|$. (b)--(c) HiZOO estimated min/mean/max/$99.9$th percentile for $\alpha_{\mathrm{HiZOO}}=10^{-8}$ and $\alpha_{\mathrm{HiZOO}}=10^{-6}$ respectively.}
  \label{fig:preliminary}
\end{figure*}

\subsection{Preliminaries}
\label{sec:prelim}
Let $\boldsymbol\theta\in\mathbb R^d$ collect the distinct trainable parameters. Write the batch loss as $L(\boldsymbol\theta)=\ell(u(\boldsymbol\theta))$, where $u=W h+b$ denotes the logits and $h=h(\boldsymbol\theta)$ the last hidden state. The output head $(W,b)$ may itself depend on $\boldsymbol\theta$. For a random direction $\mathbf z$, typically standard Gaussian, and $\mu>0$, the forward and central gradient estimates are
\begin{align*}
    \hat{\nabla}{L}_{\mathrm{fwd}}(\boldsymbol\theta;\mathbf{z})=\frac{L(\boldsymbol\theta+\mu \mathbf{z})-L(\boldsymbol\theta)}{\mu}\mathbf{z}, \qquad
    \hat{\nabla}{L}_{\mathrm{ctr}}(\boldsymbol\theta;\mathbf{z})=\frac{L(\boldsymbol\theta+\mu \mathbf{z})-L(\boldsymbol\theta-\mu \mathbf{z})}{2\mu}\mathbf{z}.
\end{align*}
MeZO uses the central estimate, regenerating $\mathbf z$ from its seed for the update. GaNsZO evaluates the model at $\boldsymbol\theta$ and $\boldsymbol\theta+\mu\mathbf z$, which also gives the change in hidden state relative to the base point.

A matrix preconditioner can change the search direction \citep{ye2018hessian}. HiZOO uses three losses $L_0=L(\boldsymbol\theta)$ and $L_\pm=L(\boldsymbol\theta\pm\mu D^{-1/2}\mathbf z)$, where $D$ is a positive diagonal matrix. With $\Delta L=L_++L_- -2L_0$, the diagonal of the centered Hessian estimator is
\[
 \frac{\Delta L}{2\mu^2}\operatorname{diag}
 \left(D^{1/2}(\mathbf z\mathbf z^\top-I)D^{1/2}\right).
\]
Our HiZOO baseline tracks an EMA of the uncentered terms $|\Delta L|D_{ii}z_i^2/(2\mu^2)$ from $D=I$ and scales the update by the new $D^{-1/2}$. HiZOO-L, a low-rank variant of HiZOO, saves memory by storing row and column statistics for each matrix (Appendix~\ref{appendix: finetune}).

\subsection{Diagonal Curvature during Fine-Tuning} \label{subsec: revisit hizoo}
Figure~\ref{fig:preliminary} compares the diagonal entries of the Hessian and the estimates used by HiZOO during fine-tuning. With the default weight $\alpha_{\mathrm{HiZOO}}=10^{-8}$ of \citet{DBLP:conf/iclr/ZhaoDYD0T25}, nearly all estimates remain close to their initial value of one (Figure~\ref{fig:1e-8}). Consequently the diagonal preconditioner scales most coordinates by nearly the same amount.

Figure~\ref{fig:gt diagonal hessian} shows that a few diagonal entries are much larger in magnitude than the rest.\footnote{A similar concentration has been observed in the spectrum of the Hessian \citep{sagun2016eigenvalues,wu2017towards}.} For entries near zero, small estimation errors can lead to large changes in the reciprocal. Sophia \citep{DBLP:conf/iclr/Liu0HL024}, for instance, clips the resulting updates and reports clipping rates above 60\%. In our HiZOO runs, increasing the weight to $10^{-6}$ gives much more variable estimates (Figure~\ref{fig:1e-6}) and the training loss diverges. These observations motivate estimating curvature along the sampled direction directly.

\section{Our Method}

We derive a scalar stepsize from a local quadratic model, describe its Gauss-Newton approximation and analyze the resulting update.
\subsection{Motivation}
A stepsize can incorporate second-order information by minimizing a local model of the loss along a search direction \citep{schaul2013no,yehudai2023locally}. For a fixed direction $\mathbf z\in\mathbb R^d$, consider the one-dimensional problem
\begin{equation}\label{eq:subproblem1}
\min_{\eta}\; L(\boldsymbol{\theta}-\eta \mathbf{z}).
\end{equation}
Approximating \(L\) by its second-order Taylor expansion around \(\boldsymbol{\theta}\) gives
\begin{equation}\label{eq:taylor1}
L(\boldsymbol{\theta}-\eta \mathbf{z}) \approx L(\boldsymbol{\theta}) - \eta\langle \mathbf{z},\nabla L(\boldsymbol{\theta})\rangle + \tfrac{1}{2}\eta^2\, \mathbf{z}^\top \nabla^2 L(\boldsymbol{\theta}) \mathbf{z}.
\end{equation}
When $\mathbf z^\top\nabla^2 L(\boldsymbol\theta)\mathbf z>0$, the minimizer of the quadratic model in Eq.~\eqref{eq:taylor1} is
\begin{equation}\label{eq:eta-opt1}
\eta^\star \;=\; \frac{\langle \mathbf{z},\nabla L(\boldsymbol{\theta})\rangle}{\mathbf{z}^\top \nabla^2 L(\boldsymbol{\theta}) \mathbf{z}}.
\end{equation}
We therefore seek an inexpensive estimate of the directional curvature
\begin{equation} \label{eq hat sigma}
\tilde{\sigma}_t \;:=\; \left.\frac{\partial^2}{\partial \mu^2}L(\boldsymbol\theta_t+\mu \mathbf{z}_t)\right|_{\mu=0}
\;=\; \mathbf{z}_t^\top \nabla^2 L(\boldsymbol\theta_t)\,\mathbf{z}_t,
\end{equation}
to set the length of each update. For isotropic directions its expectation is $\trace(\nabla^2L)$, but Eq.~\eqref{eq:eta-opt1} depends on the curvature along the particular direction drawn.

\begin{algorithm}[tb]
\caption{GaNsZO with a loss difference. The hidden-state implementation uses $\hat{\boldsymbol g}=\phi\mathbf z$ in line 10, with $\phi$ from line 7 (Section~\ref{subsec: gauss-newton stepsized zo}).}
\label{alg:GaNsZO}
\footnotesize
\begin{algorithmic}[1]
\Require Parameters $\boldsymbol\theta$, loss $L$, network $h$, outer loss $g$, steps $T$, $\mu$, $\eta$, $\alpha$, $\sigma_0=1$, distribution $\mathcal{D}$
\For{$t=0,\dots,T-1$}
  \State Sample batch $\mathcal{B}$ and seed $s$
  \Statex \textbf{(A) Two forward evaluations}
  \State Compute $\mathbf{h} \gets h(\boldsymbol\theta;\mathcal{B})$, $l \gets L(\boldsymbol\theta;\mathcal{B})$; perturb $\boldsymbol\theta \gets \text{PerturbParameters}(\boldsymbol\theta,\mu,s)$
  \State Compute $\mathbf{h}_+ \gets h(\boldsymbol\theta;\mathcal{B})$, $l_+ \gets L(\boldsymbol\theta;\mathcal{B})$; restore $\boldsymbol\theta \gets \text{PerturbParameters}(\boldsymbol\theta,-\mu,s)$
  \State Form $\Delta \mathbf{o} \gets (\mathbf{h}_+ - \mathbf{h})/\mu$
  \Statex \textbf{(B) Gauss-Newton directional curvature}
  \State $\boldsymbol{g}_h \gets \nabla_h g(h)$; $\Delta\mathbf{o}_{\text{det}} \gets \mathrm{detach}(\Delta\mathbf{o})$
  \State $\phi \gets \boldsymbol{g}_h \cdot \Delta\mathbf{o}_{\text{det}}$; $\mathbf{u} \gets \nabla_h \phi$
  \State $\hat{\sigma} \gets \Delta\mathbf{o}^\top \mathbf{u}$
  \Statex \textbf{(C) Smoothing \& ZO gradient \& update}
  \State  $\sigma \gets (1-\alpha)\sigma + \alpha\,\hat{\sigma}$
  \State  Reset random number generator with seed $s$; sample $\mathbf{z} \sim \mathcal{D}$; $\boldsymbol{\hat{g}} \gets \dfrac{l_+ - l}{\mu}\mathbf{z}$
  \State  $\boldsymbol\theta \gets \boldsymbol\theta - \eta\,\sigma^{-1}\boldsymbol{\hat{g}}$

  \Statex \textbf{Function} PerturbParameters($\boldsymbol\theta,\mu,s$):
\State \quad Reset random number generator with seed $s$
\State \quad Sample $\mathbf{z} \sim \mathcal{D}$ \hfill \text{(e.g., Gaussian or Rademacher)}
\State \quad $\boldsymbol\theta \gets \boldsymbol\theta + \mu \mathbf{z}$
\State \quad \textbf{return} $\boldsymbol\theta$
\EndFor
\end{algorithmic}
\end{algorithm}

\subsection{Gauss-Newton Stepsized ZO}
\label{subsec: gauss-newton stepsized zo}

At step $t$, fix the output head at its base value when differentiating with respect to the hidden state. Write $g_t(x)=\ell(W_t x+b_t)$ and $L_t^h(\boldsymbol\theta)=g_t(h(\boldsymbol\theta))$. This local loss agrees with $L$ at $\boldsymbol\theta_t$. Let $\mathbf h=h_t=h(\boldsymbol\theta_t)$ and let $J_h$ be its Jacobian at $\boldsymbol\theta_t$. The chain rule gives
\begin{equation}\label{eq gn decom}
\begin{aligned}
 \mathbf z_t^\top\nabla^2 L_t^h(\boldsymbol\theta_t)\mathbf z_t
 &= (J_h\mathbf z_t)^\top\nabla^2 g_t(\mathbf h)(J_h\mathbf z_t)
 +\sum_j \partial_j g_t(\mathbf h)\,\mathbf z_t^\top\nabla^2 h_j(\boldsymbol\theta_t)\mathbf z_t .
\end{aligned}
\end{equation}
We retain the first term, the Gauss-Newton quadratic form for $L_t^h$ \citep{sankar2021deeper}. With a fixed head, the left side is exactly Eq.~\eqref{eq hat sigma}. In full fine-tuning, we perturb and update all trainable parameters, including the head. The approximation retains the effect of a shared input embedding on $h$ and omits the direct change in the output projection. Appendix~\ref{app:readout} gives the distinction for OPT and Llama.

As in \citet{yuepseuzo}, we project a forward difference of hidden states onto the outer gradient. The same difference also gives a curvature estimate,
\[
 \Delta\mathbf o_t=\frac{h(\boldsymbol\theta_t+\mu\mathbf z_t)-\mathbf h}{\mu},\qquad
 \phi_t=\nabla g_t(\mathbf h)^\top\Delta\mathbf o_t,\qquad
 \hat\sigma_t=\Delta\mathbf o_t^\top\nabla^2g_t(\mathbf h)\Delta\mathbf o_t .
\]
We compute the Hessian-vector product by differentiating $\phi_t$ with respect to $\mathbf h$ while holding $\Delta\mathbf o_t$ constant. This requires access to hidden states and a twice differentiable outer loss. We retain no computation graph for either transformer pass.
For a step $-s\mathbf z_t$, the local model $L(\boldsymbol\theta_t)-s\phi_t+s^2\hat\sigma_t/2$ has minimizer $s=\phi_t/\hat\sigma_t$ when $\hat\sigma_t>0$. We smooth the curvature by
\begin{equation} \label{eq ema}
    \sigma_{t+1} = (1-\alpha_t)\sigma_t + \alpha_t \hat{\sigma} _t.
\end{equation}
Our default implementation takes the step $-\eta_t\phi_t\mathbf z_t/\sigma_{t+1}$, using the updated denominator. In Algorithm~\ref{alg:GaNsZO}, $g$ denotes $g_t$ at each step and line 10 uses $(l_+-l)/\mu$ in place of $\phi_t$. Even for a fixed head these numerators can differ at finite $\mu$. Appendix~\ref{appendix: subsec memory computation overhead} gives the implementation scale and initialization.

\subsection{Theoretical Analysis}
\label{subsec theoretical analysis}
We first analyze the loss difference in Algorithm~\ref{alg:GaNsZO} with Gaussian directions as $\mu\to0$. We then relate this result to the hidden-state projection.

\paragraph{Convergence with a shared mini-batch.}
Let $B$ denote the batch size, $\nu^2$ a bound on the variance of a single-example gradient, and $\Delta=L(\boldsymbol\theta_0)-\inf L$. Following the analysis of MeZO \citep{malladi2023fine}, we express the rate in terms of the effective dimension $\deff$ and smoothness constant $L_1$. The loss Hessian lies between $-M_t$ and $M_t$, where $M_t\succeq0$. Both $M_t$ and the mean Gauss-Newton matrix have trace at most $S=\deff L_1$. Let $\tau$ measure the variation of per-example Gauss-Newton matrices relative to $S$.

\begin{theorem}[Mini-batch convergence]\label{thm:GaNsZO}
Under Assumptions~\ref{as:loss}--\ref{as:inverse} in Appendix~\ref{app:batch}, let $R$ be uniform on $\{0,\ldots,T-1\}$, independently of the iterates. For $0<\alpha\le 1$, $0<\eta\le c\alpha^2$ and $T\ge\alpha^{-3}$, the directional-derivative limit of Algorithm~\ref{alg:GaNsZO} satisfies
\begin{equation}\label{eq:main-rate}
\mathbb E\|\nabla L(\boldsymbol\theta_R)\|^2
\le C\left(\frac{S\Delta}{\eta T}
 +\frac{\eta\nu^2}{B}+\frac{\alpha^2\nu^2\tau^2}{B^2}\right).
\end{equation}
Here $c,C>0$ depend only on the bounds in Assumption~\ref{as:inverse}.
\end{theorem}

Replacing one example changes both the directional derivative and the denominator. Lemma~\ref{lem:coupling} bounds their dependence, giving the last term of Eq.~\eqref{eq:main-rate}. For fixed $B$ and problem constants, taking $\alpha$ proportional to $\epsilon$ and $\eta$ to $\epsilon^2$ with sufficiently small constants gives $\mathbb E\|\nabla L(\boldsymbol\theta_R)\|^2\le\epsilon^2$ in $O(\epsilon^{-4})$ steps.

For equal-weight batches under these assumptions, a fixed head gives the same limit for $\phi_t$ and the loss difference. For a separate trainable head the bound holds for the body gradient with its own variance. Appendix~\ref{app:batch} bounds the effect of tying the head to the input embedding and Appendix~\ref{app:finite} quantifies finite-difference errors.

\paragraph{Benefit of directional curvature.}
Consider a full quadratic loss in fixed dimension with one eigenvalue $\kappa$ and the others equal to one. Let the Gauss-Newton matrix equal the Hessian, $\mu=0$, $\sigma_0=1$ and $\eta=\alpha$. For $1-\alpha=O(1/\kappa)$, GaNsZO halves the expected loss gap in $O(\sqrt\kappa)$ steps. The best fixed stepsize requires $\Theta(\kappa)$ steps in the worst case. At the default weight $\alpha=0.9$, the worst-case order is also $\Theta(\kappa)$ (Theorem~\ref{thm:direction}).

For dimension greater than four and $1-\alpha=O(1/\kappa)$, Proposition~\ref{prop:replay} generates the stepsizes from independent directions. This preserves their joint law before rescaling. Even after optimizing the overall scale, replay requires $\Theta(\kappa^{3/2})$ steps in the worst case for a fixed sufficiently small relative error, compared with $\Theta(\sqrt\kappa)$ for matched directions.

\section{Experiments}
\label{sec: experiments}

\suppressfloats[t]
\begin{table*}[t]
  \centering
  \caption{Accuracy in percent (F1 for DROP). For each model, \textbf{bold} marks the best ZO score in each column, including ties after rounding. First-order Adam (FO-Adam) tunes all weights. Appendices~\ref{appendix: finetune} and~\ref{app subsec more finetune} give data splits and standard deviations.}
  \resizebox{1\textwidth}{!}{
  \begin{tabular}{llrrrrrrrrrrr}
    \toprule
    \textbf{Model} & \textbf{Method} & \textbf{SST-2} & \textbf{RTE} & \textbf{CB} & \textbf{BoolQ} & \textbf{WSC} & \textbf{WiC} & \textbf{MultiRC} & \textbf{COPA} & \textbf{ReCoRD} & \textbf{DROP} & \textbf{AVG} \\
    \multicolumn{2}{l}{\textbf{Task type}}
      & \multicolumn{7}{c}{\hrulefill classification \hrulefill}
      & \multicolumn{2}{c}{\hrulefill multiple choice \hrulefill}
      & \multicolumn{1}{c}{generation}
      & \multicolumn{1}{c}{} \\
    \midrule

    \multirow{5}{*}{\textbf{OPT-1.3B}}
      & MeZO          & 88.8 & 62.2 & 68.4 & 63.5 & 58.6 & 57.9 & 56.2 & 74.3 & 71.2 & 22.1 & 62.3 \\
      & HiZOO         & 89.6 & 62.0 & 69.0 & 63.1 & \textbf{60.2} & 59.2 & 58.1 & 73.7 & 71.6 & 22.5 & 62.9 \\
      & GaNsZO$_{\alpha=1}$  & 90.8 & 62.4 & \textbf{70.2} & \textbf{64.7} & 59.0 & 59.7 & 59.1 & 75.3 & \textbf{72.2} & \textbf{24.8} & 63.8 \\
      & GaNsZO        & \textbf{91.2} & \textbf{63.3} & \textbf{70.2} & 64.0 & 58.4 & \textbf{60.1} & \textbf{59.4} & \textbf{76.0} & 72.0 & \textbf{24.8} & \textbf{63.9} \\
      \cmidrule(lr){2-13}
      & FO-Adam       & 93.0 & 68.3 & 70.8 & 69.4 & 63.2 & 63.0 & 61.3 & 76.7 & 71.7 & 26.6 & 66.4 \\

    \midrule
    \midrule

    \multirow{5}{*}{\textbf{Llama3.1-8B}}
      & MeZO          & 90.9 & 71.7 & 70.2 & 78.6 & 61.2 & 57.5 & 75.2 & 88.7 & 84.8 & 60.2 & 73.9 \\
      & HiZOO-L       & 90.9 & 71.8 & 70.8 & 77.9 & 60.5 & 57.4 & 75.1 & \textbf{89.3} & 84.8 & 58.5 & 73.7 \\
      & GaNsZO$_{\alpha=1}$  & 93.2 & 76.8 & \textbf{72.0} & 82.7 & \textbf{61.9} & 57.3 & 79.5 & 87.0 & 85.1 & 60.4 & 75.6 \\
      & GaNsZO        & \textbf{93.7} & \textbf{77.0} & 70.8 & \textbf{83.4} & 61.5 & \textbf{58.7} & \textbf{80.3} & 88.7 & \textbf{85.2} & \textbf{60.8} & \textbf{76.0} \\
      \cmidrule(lr){2-13}
      & FO-Adam       & 94.6 & 87.7 & 87.3 & 86.1 & 63.4 & 70.4 & 80.7 & 87.7 & 85.3 & 65.8 & 80.9 \\

    \bottomrule
  \end{tabular}
  }
  \label{tab:main result}
\end{table*}

We compare task scores, peak memory and training time on OPT and Llama. We also examine PEFT, structured perturbations and learning rate schedules.

\paragraph{Setup.} We use MeZO's prompt and evaluation procedure. Unless specified otherwise, ZO runs use 20,000 updates with batch size 16 and Gaussian directions. We use the hidden-state projection $\phi_t$ for GaNsZO in the main task and timing comparisons. We select the base rate, perturbation scale and checkpoint by development loss, then score the selected checkpoint on a separate evaluation split (Appendix~\ref{appendix: finetune}).

\begin{figure*}[tb]
  \centering

  \begin{subfigure}[t]{0.46\textwidth}
    \centering
    \includegraphics[width=\textwidth]{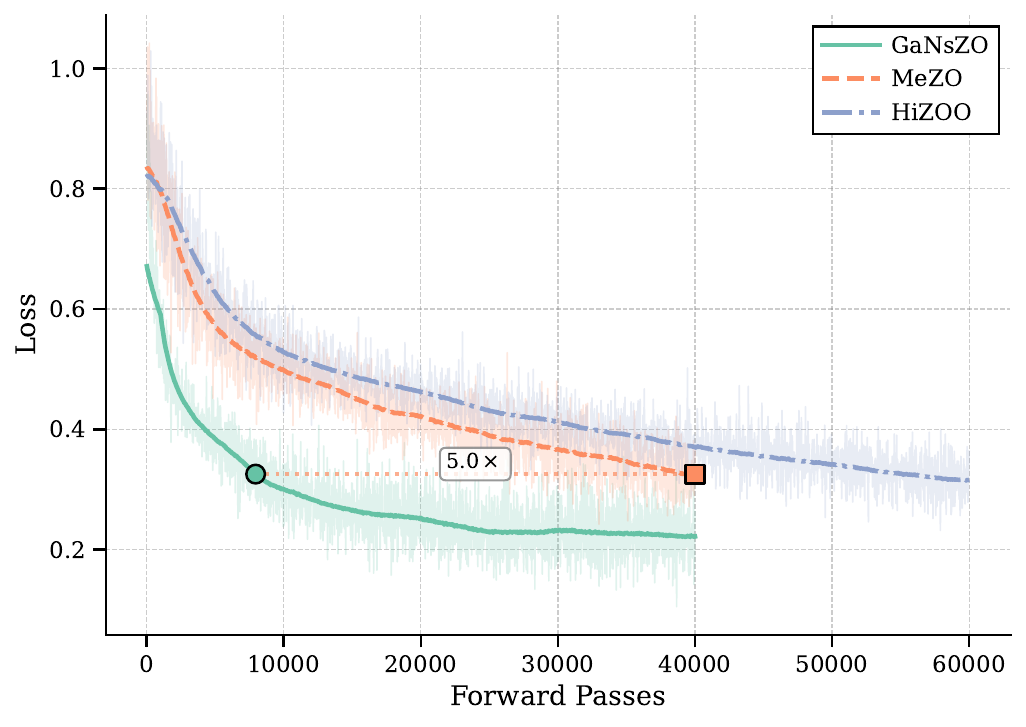}
    \caption{SST-2}
    \label{fig:SST2_loss}
  \end{subfigure}
  \hfill
  \begin{subfigure}[t]{0.46\textwidth}
    \centering
    \includegraphics[width=\textwidth]{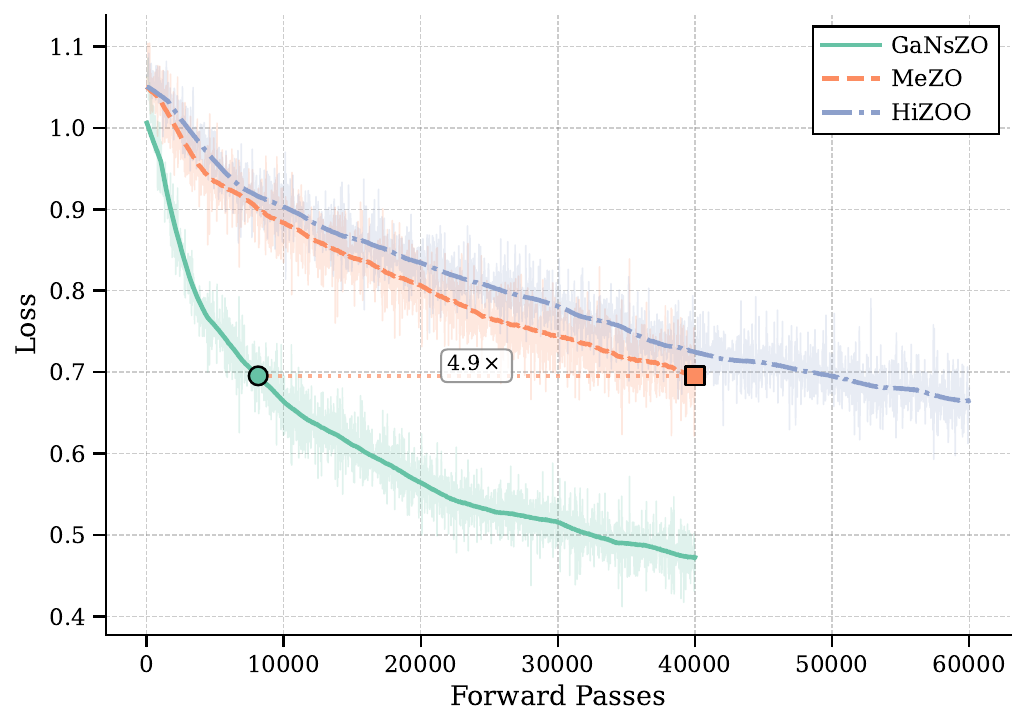}
    \caption{CB}
    \label{fig:CB_loss}
  \end{subfigure}

  \caption{Training loss on OPT-1.3B. GaNsZO reaches MeZO's loss at 40,000 passes (square) in about 8,000 passes on SST-2 and 8,200 on CB (circles). Excluding logging, updates take two passes for MeZO and GaNsZO and three for HiZOO.}
  \label{fig:loss curve}
\end{figure*}

\subsection{Autoregressive Model Performance} \label{subsec: autoregressive}
Table~\ref{tab:main result} compares GaNsZO's adaptive stepsize with a fixed stepsize (MeZO) and diagonal preconditioning (HiZOO on OPT and HiZOO-L on Llama). We fully fine-tune both OPT and Llama with FO-Adam. Appendix~\ref{app subsec more finetune} also reports results on RoBERTa-large.

GaNsZO has the highest mean score among the ZO methods on both models. It improves on MeZO on nine tasks per model. The exceptions are WSC on OPT ($-0.2$ points) and COPA on Llama (a tie). With $\alpha=0.9$ the mean scores are 63.9 and 76.0, compared with 63.8 and 75.6 for $\alpha=1$.

Figure~\ref{fig:loss curve} counts forward passes to a common training-loss threshold. The methods log the loss at different points in the update. The cost of an update also includes parameter operations and, for GaNsZO, outer derivatives.

We estimate time to MeZO's final smoothed training loss by multiplying the first crossing step by measured time per update. The geometric mean speedups are $5.95\times$ over HiZOO on ten OPT tasks and $4.49\times$ over HiZOO-L on eight Llama tasks. HiZOO-L did not reach the target on WSC or COPA (Appendix~\ref{appendix:wallclock ttt}).

\subsection{Memory Overhead Comparison}
\begin{figure}[t]
\centering
\begin{minipage}{0.46\textwidth}
\centering
\small
\setlength{\tabcolsep}{2.5pt}
\vspace{2pt}
\begin{tabular}{@{}llccc@{}}
\toprule
Model & Algorithm & SST-2 & WiC & COPA \\
\midrule
OPT-1.3B & MeZO    & 0.15s & 0.17s & 0.12s \\
         & HiZOO   & 0.30s & 0.34s & 0.25s \\
         & HiZOO-L & 0.33s & 0.37s & 0.28s \\
         & GaNsZO  & 0.16s & 0.18s & 0.13s \\
\midrule
Llama3.1-8B & MeZO    & 0.73s & 0.85s & 0.56s \\
            & HiZOO   & 1.52s & 1.70s & 1.23s \\
            & HiZOO-L & 1.62s & 1.80s & 1.33s \\
            & GaNsZO  & 0.73s & 0.85s & 0.56s \\
\bottomrule
\end{tabular}
\captionof{table}{Seconds per update averaged over 100 steps with batch size 16 on a single NVIDIA 5880 (48~GiB).}
\label{tab:wallclock}
\end{minipage}
\hfill
\begin{minipage}{0.52\textwidth}
\centering
\includegraphics[width=\linewidth]{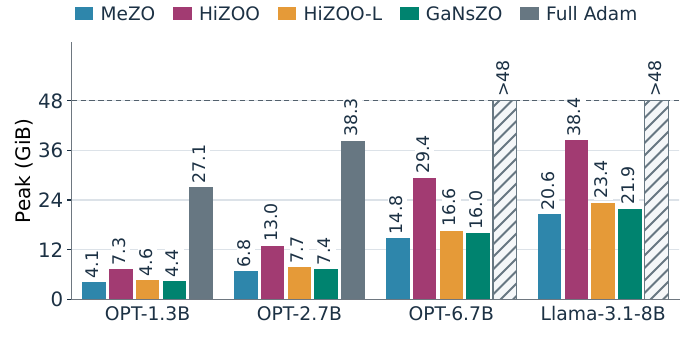}
 \caption{Peak memory on MultiRC at batch size one. The dashed line marks the 48~GiB device limit.}
\label{fig:Memory_comparison}
\end{minipage}
\end{figure}

Of the ten tasks, MultiRC has the longest inputs on average (374 tokens per candidate on OPT and 373 on Llama with sampling seed~0). It thus has the largest mean memory footprint for the last hidden states retained by GaNsZO.
We compare peak GPU memory at batch size one, the smallest batch that permits a training update (Figure~\ref{fig:Memory_comparison}). On OPT-1.3B, full fine-tuning with Adam uses $6.16$ times as much memory as GaNsZO (27.1 versus 4.4~GiB). Adam exceeds the 48~GiB limit on OPT-6.7B and Llama-3.1-8B. On Llama, GaNsZO uses 21.9~GiB, 43\% less than HiZOO (38.4~GiB), 6.4\% less than HiZOO-L (23.4~GiB) and 1.3~GiB more than MeZO (20.6~GiB).

The temporary storage for hidden states and logits grows with the batch. For token-level cross-entropy we differentiate the outer loss in chunks (Appendix~\ref{appendix: subsec memory computation overhead}).

\subsection{Wall-Clock Time per Update}
On the six model--task pairs in Table~\ref{tab:wallclock}, GaNsZO takes at most 0.01 seconds more per update than MeZO at the reported precision, including the outer derivatives. Both updates use two transformer passes. For HiZOO and HiZOO-L, the benchmark timer includes three loss evaluations for the update and one for logging.

\begin{table*}[t]
  \centering
  \caption{OPT-1.3B scores with prefix tuning, LoRA, Rademacher directions and low-rank perturbations. \textbf{Bold} marks column maxima within each block, including ties after rounding. LOZO w/ GaNsZO pairs LOZO directions with the GaNsZO stepsize.}
  \resizebox{\textwidth}{!}{
  \begin{tabular}{llllllllllll}
    \toprule
    Task    & \textbf{SST-2} & \textbf{RTE} & \textbf{CB} & \textbf{BoolQ} & \textbf{WSC} & \textbf{WiC} & \textbf{MultiRC} & \textbf{COPA} & \textbf{ReCoRD} & \textbf{DROP} & \textbf{AVG} \\
    Task type & \multicolumn{7}{c}{\hrulefill classification \hrulefill} & \multicolumn{2}{c}{\hrulefill multiple choice \hrulefill} & generation \\
    \midrule
MeZO
(prefix) &88.7 & 64.6 & 69.6 & \textbf{64.4} & 57.7 & \textbf{57.9} & \textbf{56.5} & \textbf{72.0} & 70.3 & 22.9 & 62.5\\
HiZOO
(prefix)&88.7 & \textbf{65.0} & 69.6 & 63.6 & 54.8 & 57.5 & 54.5 & \textbf{72.0} & 70.2 & 21.7 & 61.8 \\
GaNsZO
(prefix)&\textbf{90.8} & \textbf{65.0} & \textbf{71.5} & 63.8 & \textbf{59.6} & 57.7 & \textbf{56.5} & \textbf{72.0} & \textbf{70.8} & \textbf{23.6} & \textbf{63.1}\\
\midrule
MeZO
(LoRA)&88.5 & 59.9 & 69.6 & 63.0 & 54.8 & 58.2 & \textbf{58.2} & 76.0 & 70.6 & 23.2 & 62.2\\
HiZOO
(LoRA)&88.5 & \textbf{64.6} & 69.6 & \textbf{63.1} & 54.8 & \textbf{60.6} & \textbf{58.2} & 76.0 & \textbf{72.5} & 23.1 & 63.1\\
GaNsZO
(LoRA)&\textbf{90.4} & 63.7 & \textbf{73.4} & 62.8 & \textbf{57.7} & 59.2 & \textbf{58.2} & \textbf{77.0} & 71.7 & \textbf{24.1} & \textbf{63.8}\\
\midrule
\midrule
MeZO
(Rademacher) &86.6 & 61.3 & \textbf{67.8} & 62.6 & \textbf{58.7} & 53.6 & 58.4 & \textbf{75.0} & 70.6 & 22.5 & 61.7\\
HiZOO
(Rademacher)&87.1 & 61.5 & \textbf{67.8} & 61.4 & 54.8 & \textbf{57.4} & \textbf{59.4} & 74.0 & 70.8 & 23.1 & 61.7\\
GaNsZO
(Rademacher)&\textbf{90.1} & \textbf{61.8} & \textbf{67.8} & \textbf{63.2} & \textbf{58.7} & 56.6 & \textbf{59.4} & \textbf{75.0} & \textbf{72.3} & \textbf{25.4} & \textbf{63.0}\\
\midrule
LOZO & 90.4 & \textbf{61.3} & \textbf{67.8} & 60.8 & 56.7 & 55.1 & 58.6 & \textbf{73.0} & \textbf{71.2} & 21.9 & 61.7\\
LOZO w/ GaNsZO &\textbf{91.2} & 61.0 & \textbf{67.8} & \textbf{64.9} & \textbf{58.7} & \textbf{57.2} & \textbf{59.2} & \textbf{73.0} & 70.6 & \textbf{24.6} & \textbf{62.8} \\
\bottomrule
  \end{tabular}
  }
  \label{tab:PEFT}
\end{table*}
\subsection{Compatibility with PEFT Methods}
Prefix tuning and LoRA keep the OPT output head fixed. With prefix tuning, GaNsZO scores 63.1 on average, compared with 62.5 for MeZO and 61.8 for HiZOO. With LoRA the corresponding scores are 63.8, 62.2 and 63.1 (Table~\ref{tab:PEFT}).

\subsection{Robustness across Perturbation Distributions and Low-Rank Directions}
With Rademacher directions on OPT-1.3B, GaNsZO achieves a mean score of 63.0. MeZO and HiZOO each score 61.7 (Table~\ref{tab:PEFT}). Appendix~\ref{app:batch} gives a convergence bound for Rademacher directions when the incoming EMA is clipped.

LOZO samples low-rank perturbations of matrix parameters as $\mathbf z=\mathbf U\mathbf V^\top$. Using the GaNsZO stepsize with these perturbations raises the mean score from 61.7 to 62.8 (Table~\ref{tab:PEFT}). These experiments measure task performance. The quadratic rate in Theorem~\ref{thm:direction} uses Gaussian directions.

\subsection{Analysis and Ablations}
\label{subsec:ablation}

\begin{figure}[t]
    \centering
    \begin{subfigure}[t]{0.32\linewidth}
        \centering
        \includegraphics[width=\linewidth]{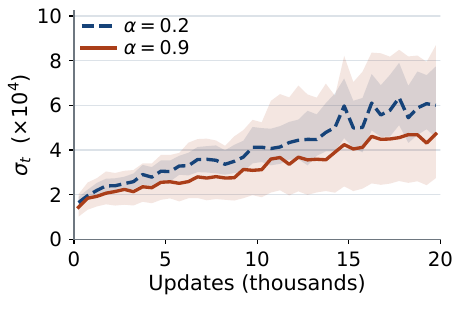}
        \caption{Curvature EMA}
        \label{fig:sigma}
    \end{subfigure}
    \hfill
    \begin{subfigure}[t]{0.32\linewidth}
        \centering
        \includegraphics[width=\linewidth]{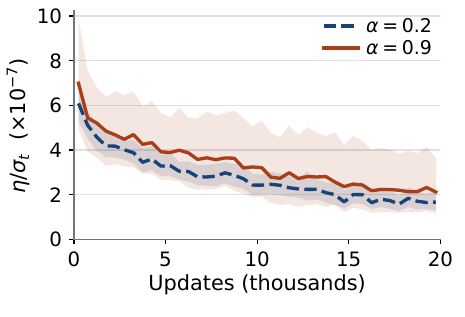}
        \caption{Effective stepsize}
        \label{fig:lr_eff}
    \end{subfigure}
    \hfill
    \begin{subfigure}[t]{0.32\linewidth}
        \centering
        \includegraphics[width=\linewidth]{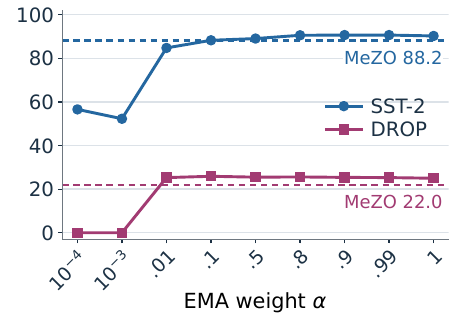}
        \caption{Task score (\%) vs.\ $\alpha$.}
        \label{fig:ablation_lambda}
    \end{subfigure}
    \caption{Panels (a,b) show 500-step medians and quartiles for OPT-1.3B on SST-2 (20,000 updates, $\eta=10^{-2}$). Panel (c) plots Llama SST-2 accuracy and OPT DROP F1 at 10,000 steps with equally spaced $\alpha$ labels and dashed MeZO baselines.}
    \label{fig:ema_ablation}
\end{figure}

The curvature scale grows over training on SST-2 (Figure~\ref{fig:sigma}). With $\alpha=0.9$ and a constant base rate, the median effective stepsize falls from $5.42\times10^{-7}$ in the first 2,000 updates to $2.19\times10^{-7}$ in the last 2,000 (Figure~\ref{fig:lr_eff}).

\paragraph{Effect of the EMA Weight.} At $\alpha=1$ each step uses only the current estimate. For all tested weights from $0.1$ to $1$, GaNsZO outperforms MeZO on both tasks in Figure~\ref{fig:ablation_lambda}. Appendix~\ref{app subsec:ablation} reports the lower tail of the denominator distribution with and without smoothing.

\begin{figure}[!ht]
    \centering
    \includegraphics[width=\linewidth]{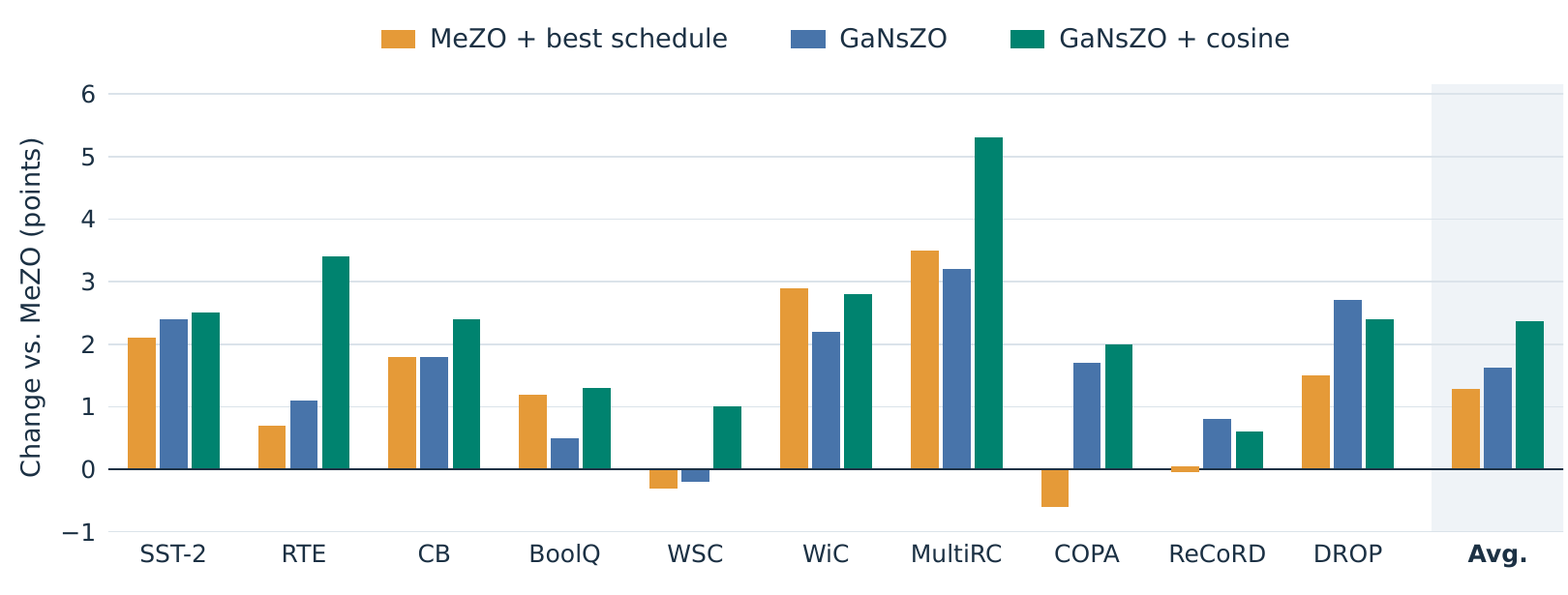}
    \caption{Change from constant-rate MeZO on OPT-1.3B, in percentage points. The post hoc MeZO reference takes the highest three-seed mean per task over three schedules. The mark at zero on ReCoRD indicates a tie. Avg.\ weights the ten tasks equally. Table~\ref{tab:lrsched-full} gives the scores.}
    \label{fig:lrsched}
\end{figure}

\paragraph{Learning Rate Schedules.}
Can a prescribed decay schedule account for the gain over MeZO? On OPT, linear, cosine and exponential decay all improve MeZO's ten-task mean (Table~\ref{tab:lrsched-full}). Using the ten task means before rounding the overall average, GaNsZO gains 1.62 points over constant-rate MeZO. Its lead is 0.44 over exponential decay, the best single MeZO schedule, and 0.34 over a post hoc reference that chooses the best schedule separately for each task (Figure~\ref{fig:lrsched}).

Applying cosine decay to GaNsZO's base rate while retaining Eq.~\eqref{eq ema} raises the ten-task mean by 0.75 points, from 63.94 to 64.69. Scores improve on eight tasks, with the largest gains on RTE (2.3 points) and MultiRC (2.1 points). Of the three schedules, we tested only cosine decay with GaNsZO.

\begin{samepage}
With cosine decay for both methods, GaNsZO leads MeZO by 1.50 points on average. The methods also differ in their slope estimates. MeZO uses a central loss difference and GaNsZO a one-sided hidden-state projection. Proposition~\ref{prop:replay} isolates directional matching on a quadratic.\par
\end{samepage}

\FloatBarrier
\section{Conclusions}
\label{sec: conclusions}
GaNsZO uses a single change in hidden state to estimate the slope and curvature of a one-dimensional model. Our analysis identifies the role of the output head and bounds the dependence induced by a shared mini-batch. On quadratics, the spectrum and the EMA weight determine the benefit of matching the stepsize to the direction. On OPT and Llama, GaNsZO improves mean task scores at a per-step cost close to MeZO's in Table~\ref{tab:wallclock}. The gain from cosine decay on OPT suggests studying how to schedule the base rate alongside curvature adaptation.

\subsection*{Reproducibility Statement}

The training and evaluation code is available at \url{https://github.com/YangBigMn/GaNsZO}. The settings for the reported runs are in Appendices~\ref{appendix: finetune} and~\ref{appendix additional exp}.

%\acks{We thank Zhongguancun Academy for providing the GPU resources used in this work.
%Z.~Lin was supported by the Beijing Natural Science Foundation (No.~L257007) and the Beijing Major Science and Technology Project (Nos.~Z251100008425006 and Z261100001226070).
%}

\appendix

\section{Details of Experiments in Main Text} \label{appendix: finetune}

\paragraph{Datasets.}
We follow the prompt design of \citet{malladi2023fine} on tasks including GLUE and SuperGLUE \citep{wang2018glue,wang2019superglue}. We sample 1,024 training and 512 development examples from the training split, with three exceptions. For all methods the training/development counts are 144/100 on CB \citep{de2019commitmentbank}, 448/100 on WSC \citep{levesque2012winograd} and 288/100 on COPA \citep{roemmele2011choice}. For final evaluation we sample up to 1,024 examples from the benchmark validation split. SST-2 \citep{socher2013recursive}, RTE \citep{dagan2005pascal}, CB, WSC, WiC \citep{pilehvar2018wic} and COPA use all 872, 277, 56, 104, 638 and 100 examples, respectively. BoolQ \citep{clark2019boolq}, MultiRC \citep{khashabi2018looking}, ReCoRD \citep{zhang2018record} and DROP \citep{dua2019drop} each use 1,024. The sampling seed ($0$, $42$ or $2026$) selects the data subsets, while a separate seed controls training randomness (42 in the reference runs).

\paragraph{Hyperparameters.}
ZO runs use 20,000 updates at batch size 16 unless specified. FO-Adam uses five epochs at the largest batch size that fits. We use a maximum sequence length of 2,048 tokens and select the checkpoint of lowest development loss. Development evaluations are 2,000 steps apart, or 500 on OPT and 1,000 on Llama for timing runs. Most experiments use one NVIDIA 5880 (48~GiB). Some full fine-tuning runs use one H800 (80~GiB).
For the ZO scores in Table~\ref{tab:main result}, the grids in Table~\ref{tab:hyperparameter} include two base rates per method at $\mu=10^{-3}$ and two smoothing weights for HiZOO and HiZOO-L. We tune on the development set and take $\alpha=0.9$ for GaNsZO unless specified.

\begin{table}[!htb]
  \centering
  \caption{Hyperparameter grids for OPT-1.3B and Llama-3.1-8B with zero weight decay.}
  \small
  \setlength{\tabcolsep}{4pt}
  \begin{tabular}{@{}lcccc@{}}
    \toprule
    Experiment & Batch size & Learning rate & $\mu$ & Other settings \\
    \midrule
    MeZO & 16 & $\left\{1e-6,1e-7\right\}$ & $1e-3$ & --- \\
    MeZO (prefix) & 16 & $\left\{1e-2,1e-3\right\}$ & $1e-1$ & \#prefix tokens = 5 \\
    MeZO (LoRA) & 16 & $\left\{ 1e-4,5e-5\right\}$ & $1e-2$ & $(r,\alpha)$ = (8,16) \\
    \midrule
    HiZOO, HiZOO-L & 16 & $\left\{1e-6,1e-7\right\}$ & $1e-3$ & $\alpha_{\text{HiZOO}}$ = $\left\{1e-7,1e-8\right\}$ \\
    HiZOO (prefix) & 16 & $\left\{1e-2,1e-3\right\}$ & $1e-1$ & \#prefix tokens = 5 \\
    & & & & $\alpha_{\text{HiZOO}}$ = $\left\{1e-7,1e-8\right\}$ \\
    HiZOO (LoRA) & 16 & $\left\{ 1e-4,5e-5\right\}$ & $1e-2$ & $(r,\alpha)$ = (8,16) \\
    & & & & $\alpha_{\text{HiZOO}}$ = $\left\{1e-7,1e-8\right\}$ \\
    \midrule
    LOZO & 16 & $\left\{1e-6,1e-7\right\}$ & $1e-3$ & $r$ = $\left\{1,2\right\}$ \\
    & & & & Step interval = $\left\{50,100\right\}$ \\
    \midrule
    GaNsZO & 16 & $\left\{1e-2,1e-3\right\}$ & $1e-3$ & $\alpha_{\text{EMA}}$ = 0.9 \\
    GaNsZO (prefix) & 16 & $\left\{1e-2,1e-3\right\}$ & $1e-1$ & \#prefix tokens = 5 \\
    & & & & $\alpha_{\text{EMA}}$ = 0.9 \\
    GaNsZO (LoRA) & 16 & $\left\{ 1e-2,1e-3\right\}$ & $1e-2$ & $(r,\alpha)$ = (8,16) \\
    & & & & $\alpha_{\text{EMA}}$ = 0.9 \\
    \midrule
    FO-Adam (OPT-1.3B) & 4,8 & $\left\{1e-4,5e-5\right\}$ & --- & --- \\
    FO-Adam (Llama-3.1-8B) & 1,2 & $\left\{1e-4,5e-5\right\}$ & --- & --- \\
    \bottomrule
  \end{tabular}
  \label{tab:hyperparameter}
\end{table}

\newpage
\paragraph{HiZOO-L.}
For an $n\times m$ parameter matrix, initialize vectors $r,c$ of lengths $n,m$ to ones. Index the diagonal in Section~\ref{sec:prelim} by weight coordinates, with $D_{ij}=1/(r_i c_j)$. For noise $Z$ and smoothing weight $\gamma$, put $T_{ij}=|\Delta L|D_{ij}Z_{ij}^2/(2\mu^2)$ and update
\[
 r_i^+=(1-\gamma)r_i+\gamma\sum_jT_{ij},\qquad
 c_j^+=(1-\gamma)c_j+\gamma\sum_iT_{ij}.
\]
Recompute $D^+$ from $r^+,c^+$ and subtract $\eta(L_+-L_-)Z_{ij}/(2\mu\sqrt{D_{ij}^+})$ from each weight. This stores $n+m$ values across updates. Other tensor shapes use the ordinary diagonal rule.

\paragraph{Rademacher directions and LOZO.}
For the Rademacher comparison in Table~\ref{tab:PEFT}, use $z_i=2b_i-1$ in each trainer, including HiZOO, with independent $b_i\sim\operatorname{Bernoulli}(1/2)$. Then $\mathbb E[\mathbf z\mathbf z^\top]=I$. These directions offer an alternative to Gaussian probes in both variance and sampling cost \citep{ma2025revisiting,dang2025fzoo}.

On OPT, GaNsZO's mean advantage over MeZO is 1.6 points for Gaussian and 1.3 for Rademacher directions (Tables~\ref{tab:main result} and~\ref{tab:PEFT}).

LOZO \citep{DBLP:conf/iclr/ChenZCYW25} samples a perturbation $\mathbf Z_k=\mathbf U_k\mathbf V_k^\top$ for each weight matrix $\mathbf W_k\in\mathbb R^{m_k\times n_k}$. The factors $\mathbf U_k\in\mathbb R^{m_k\times r_k}$ and $\mathbf V_k\in\mathbb R^{n_k\times r_k}$ have $r_k\ll\min(m_k,n_k)$ columns. Write $\mathbf W=(\mathbf W_k)_{k=1}^K$ and $\mathbf Z=(\mathbf Z_k)_{k=1}^K$. The central difference estimator is
\begin{align}
\label{eq:LGE for partial}
    \hat{\nabla}_{\mathbf W_k} L(\mathbf W)
    =\frac{L(\mathbf W+\mu\mathbf Z)-L(\mathbf W-\mu\mathbf Z)}{2\mu}
    \frac{\mathbf Z_k}{r_k} .
\end{align}
In practice, LOZO refreshes the factors $\mathbf V_k$ in Eq.~\eqref{eq:LGE for partial} periodically and samples new $\mathbf U_k$ at each step.

The direction distribution matters. For example, when $H$ is diagonal, $\mathbf z^\top H\mathbf z=\trace H$ for every Rademacher draw, whereas this quantity varies for Gaussian draws if $H\ne0$.

\section{Additional Experiments} \label{appendix additional exp}

\subsection{Additional Fine-Tuning Results}
\label{app subsec more finetune}

\begin{table*}[!htb]
  \centering
  \caption{Means and standard deviations for Table~\ref{tab:main result} over sampling seeds $\{0,42,2026\}$. GaNsZO$_1$ uses $\alpha=1$. \textbf{Bold} marks the highest ZO means, including ties after rounding. FO-Adam updates all parameters of both models.}
  \setlength{\tabcolsep}{3.6pt}
  \spaceskip=0.14em
  \resizebox{1\textwidth}{!}{
  \begin{tabular}{llrrrrrrrrrrr}
    \toprule
    \textbf{Model} & \textbf{Method} & \textbf{SST-2} & \textbf{RTE} & \textbf{CB} & \textbf{BoolQ} & \textbf{WSC} & \textbf{WiC} & \textbf{MultiRC} & \textbf{COPA} & \textbf{ReCoRD} & \textbf{DROP} & \textbf{AVG} \\
    \multicolumn{2}{l}{\textbf{Task type}}
      & \multicolumn{7}{c}{\hrulefill classification \hrulefill}
      & \multicolumn{2}{c}{\hrulefill multiple choice \hrulefill}
      & \multicolumn{1}{c}{generation}
      & \multicolumn{1}{c}{} \\
    \midrule
    \multirow{5}{*}{\textbf{OPT-1.3B}}
      & MeZO                & 88.8 $\pm$ 0.6 &  62.2 $\pm$ 3.4  &  68.4 $\pm$ 1.0  &  63.5 $\pm$ 1.2  &  58.6 $\pm$ 1.0  &  57.9 $\pm$ 1.7  &  56.2 $\pm$ 1.4  &  74.3 $\pm$ 1.5  &  71.2 $\pm$ 1.0  &  22.1 $\pm$ 0.6  &  62.3 $\pm$ 0.5  \\
      & HiZOO               &  89.6 $\pm$ 0.8  &  62.0 $\pm$ 2.5  &  69.0 $\pm$ 1.0  &  63.1 $\pm$ 2.2  &  \textbf{60.2} $\pm$ 2.0  &  59.2 $\pm$ 3.2  &  58.1 $\pm$ 1.6  &  73.7 $\pm$ 0.6  &  71.6 $\pm$ 0.8  &  22.5 $\pm$ 0.7  &  62.9 $\pm$ 0.6 \\
      & GaNsZO$_{1}$  &  90.8 $\pm$ 0.6   &   62.4 $\pm$ 1.4   &   \textbf{70.2} $\pm$ 1.0   &   \textbf{64.7} $\pm$ 0.6   &   59.0 $\pm$ 2.6   &   59.7 $\pm$ 2.0   &   59.1 $\pm$ 0.3   &   75.3 $\pm$ 1.5   &   \textbf{72.2} $\pm$ 0.5   &   \textbf{24.8} $\pm$ 0.5   &   63.8 $\pm$ 0.4  \\
      & GaNsZO              &  \textbf{91.2} $\pm$ 0.7  &  \textbf{ 63.3} $\pm$ 1.3   &   \textbf{70.2} $\pm$ 1.0   &   64.0 $\pm$ 1.6   &   58.4 $\pm$ 2.3   &   \textbf{60.1} $\pm$ 3.0   &   \textbf{59.4} $\pm$ 0.8   &   \textbf{76.0} $\pm$ 1.0   &   72.0 $\pm$ 0.8   &   \textbf{24.8} $\pm$ 0.9   &   \textbf{63.9} $\pm$ 0.5  \\
      \cmidrule(lr){2-13}
      & FO-Adam &  93.0 $\pm$ 1.0   &   68.3 $\pm$ 3.1   &   70.8 $\pm$ 2.7   &   69.4 $\pm$ 3.5   &   63.2 $\pm$ 1.4   &   63.0 $\pm$ 1.2   &   61.3 $\pm$ 2.5   &   76.7 $\pm$ 2.1   &   71.7 $\pm$ 0.8   &   26.6 $\pm$ 1.1   &   66.4 $\pm$ 0.7  \\
    \midrule
    \midrule
    \multirow{5}{*}{\textbf{Llama3.1-8B}}
      & MeZO                &  90.9 $\pm$ 1.4   &   71.7 $\pm$ 2.9   &   70.2 $\pm$ 1.0   &   78.6 $\pm$ 1.7   &   61.2 $\pm$ 2.0   &   57.5 $\pm$ 1.8   &   75.2 $\pm$ 2.7   &   88.7 $\pm$ 2.1   &   84.8 $\pm$ 0.9   &   60.2 $\pm$ 3.6   &   73.9 $\pm$ 0.7  \\
      & HiZOO-L             &  90.9 $\pm$ 1.2   &   71.8 $\pm$ 2.4   &   70.8 $\pm$ 1.0   &   77.9 $\pm$ 1.5   &   60.5 $\pm$ 2.6   &   57.4 $\pm$ 2.3   &   75.1 $\pm$ 2.9   &   \textbf{89.3} $\pm$ 2.3   &   84.8 $\pm$ 0.9   &   58.5 $\pm$ 2.3   &   73.7 $\pm$ 0.7  \\
      & GaNsZO$_{1}$ &  93.2 $\pm$ 0.6   &   76.8 $\pm$ 1.3   &   \textbf{72.0 }$\pm$ 2.7   &   82.7 $\pm$ 0.9   &   \textbf{61.9} $\pm$ 1.4   &   57.3 $\pm$ 2.7   &   79.5 $\pm$ 2.8   &   87.0 $\pm$ 1.0   &   85.1 $\pm$ 1.0   &   60.4 $\pm$ 2.3   &   75.6 $\pm$ 0.6  \\
      & GaNsZO              &  \textbf{93.7} $\pm$ 0.8   &   \textbf{77.0} $\pm$ 1.7   &   70.8 $\pm$ 1.0   &   \textbf{83.4} $\pm$ 0.6   &   61.5 $\pm$ 1.9   &   \textbf{58.7} $\pm$ 1.7   &   \textbf{80.3} $\pm$ 2.3   &   88.7 $\pm$ 2.1   &   \textbf{85.2} $\pm$ 1.1   &   \textbf{60.8} $\pm$ 2.2   &   \textbf{76.0} $\pm$ 0.5  \\
      \cmidrule(lr){2-13}
      & FO-Adam           &  94.6 $\pm$ 1.0   &   87.7 $\pm$ 2.7   &   87.3 $\pm$ 2.1   &   86.1 $\pm$ 2.1   &   63.4 $\pm$ 1.0   &   70.4 $\pm$ 3.6   &   80.7 $\pm$ 1.8   &   87.7 $\pm$ 1.2   &   85.3 $\pm$ 1.2   &   65.8 $\pm$ 1.2   &   80.9 $\pm$ 0.6  \\
    \midrule
    \bottomrule
  \end{tabular}
  }
  \label{tab:complete main result}
\end{table*}

For each sampling seed in Table~\ref{tab:complete main result}, we evaluate the checkpoint selected by development loss. The mean gives each task the same weight. The post hoc comparison in Figure~\ref{fig:lrsched} selects a schedule using the three-seed evaluation means in Table~\ref{tab:lrsched-full}.

\pagebreak[3]
\paragraph{Learning rate schedules on OPT-1.3B.}
\begin{table}[!htb]
\centering
\caption{Results for Figure~\ref{fig:lrsched} over sampling seeds $\{0,42,2026\}$. We report mean $\pm$ standard deviation for accuracy (F1 for DROP) in percent.}
\label{tab:lrsched-full}
  \setlength{\tabcolsep}{3.6pt}
  \spaceskip=0.14em
 \resizebox{1\textwidth}{!}{
\begin{tabular}{lccccccccccc}
\toprule
Method & SST-2 & RTE & CB & BoolQ & WSC& WiC& MultiRC  & COPA & ReCoRD  & DROP & \textbf{AVG} \\
\midrule
MeZO (const)
 & 88.8 $\pm$ 0.6 &  62.2 $\pm$ 3.4  &  68.4 $\pm$ 1.0  &  63.5 $\pm$ 1.2  &  58.6 $\pm$ 1.0  &  57.9 $\pm$ 1.7  &  56.2 $\pm$ 1.4  &  74.3 $\pm$ 1.5  &  71.2 $\pm$ 1.0  &  22.1 $\pm$ 0.6  &  62.3 $\pm$ 0.5 \\
\quad + linear
 & 89.9$\pm$0.6 & 62.7$\pm$1.3 & 69.6$\pm$1.4 & 64.3$\pm$1.4 & 58.3$\pm$5.3& 60.1$\pm$0.6& 59.6$\pm$1.3 & 73.7$\pm$1.2
 & 71.0$\pm$0.8  & 23.4$\pm$0.8  & 63.3$\pm$0.3 \\
\quad + cosine
 & 89.8$\pm$1.4 & 62.5$\pm$1.2 & 70.2$\pm$1.0 & 64.1$\pm$1.4 & 57.4$\pm$5.3& 60.8$\pm$0.6& 59.0$\pm$0.7 & 73.3$\pm$1.2
 & 71.2$\pm$0.8  & 23.6$\pm$0.9  & 63.2$\pm$0.3 \\
\quad + exp.
 & 90.9$\pm$0.2 & 62.9$\pm$3.1 & 70.2$\pm$1.0 & 64.7$\pm$1.8 & 58.3$\pm$5.3& 60.6$\pm$1.6& 59.7$\pm$2.7 & 73.0$\pm$4.7
 & 71.1$\pm$0.7  & 23.6$\pm$1.8  & 63.5$\pm$1.1 \\
\midrule
GaNsZO ($\alpha{=}0.9$)
 & 91.2$\pm$0.7 & 63.3$\pm$1.3 & 70.2$\pm$1.0 & 64.0$\pm$1.6 & 58.4$\pm$2.3& 60.1$\pm$3.0& 59.4$\pm$0.8 & 76.0$\pm$1.0
 & 72.0$\pm$0.8  & 24.8$\pm$0.9  & 63.9$\pm$0.5 \\
GaNsZO + cosine
 & 91.3$\pm$0.3 & 65.6$\pm$1.9 & 70.8$\pm$2.2 & 64.8$\pm$0.8 & 59.6$\pm$2.4 & 60.7$\pm$1.9 & 61.5$\pm$0.5 & 76.3$\pm$0.4 & 71.8$\pm$0.2 & 24.5$\pm$0.7 & 64.7$\pm$1.1 \\
\bottomrule
\end{tabular}
}
\end{table}
Over 20,000 updates, MeZO starts at $\eta_0=10^{-6}$ and GaNsZO at $\eta_0=10^{-2}$ with $\alpha=0.9$. For $x=t/20000$ the three schedules multiply $\eta_0$ by
\[
 1-0.9x\quad\text{(linear)},\quad
 0.55+0.45\cos(\pi x)\quad\text{(cosine)},\quad
 0.1^x\quad\text{(exponential)}.
\]

\paragraph{RoBERTa-large.}
\begin{table}[!htb]
  \centering
  \caption{RoBERTa-large (350M) with $k=512$ training examples per class \citep{malladi2023fine,DBLP:conf/iclr/ZhaoDYD0T25}. Entries are means over three seeds. \textbf{Bold} marks the best full fine-tuning result.}
  \begin{tabular}{llllllllllll}
    \toprule
    Task    & \textbf{SST-2} & \textbf{SST-5} & \textbf{SNLI} & \textbf{MNLI} & \textbf{TREC} & \textbf{RTE} & \textbf{AVG}  \\
    Task type & \multicolumn{2}{c}{\hrulefill sentiment \hrulefill} & \multicolumn{2}{c}{\hrulefill inference \hrulefill} & topic & inference & \\
    \midrule
    MeZO &93.5&\textbf{55.1}&85.4&79.5&91.3&77.9&80.5\\
    MeZO (LoRA)& 90.2&44.3&74.2&65.7&56.6&71.8&67.1\\
    MeZO (prefix)& 93.3&54.4&83.9&75.5&90.6&69.1&77.8\\
    \midrule
    HiZOO& 93.6&54.1&80.4&\textbf{79.6}&89.2&72.2&78.2\\
    HiZOO (LoRA)& 90.0&42.6&73.6&66.5&52.2&72.0&66.2\\
    HiZOO (prefix)& 92.8&55.4&84.2&75.6&90.6&69.1&78.0\\
    \midrule
    GaNsZO &\textbf{96.9}&54.9&\textbf{85.8}&79.3&\textbf{93.2}&\textbf{79.1}&\textbf{81.5}\\
    GaNsZO (LoRA)& 90.1&45.1&75.3&67.1&58.4&73.3&68.2\\
    GaNsZO (prefix)& 93.4&54.3&84.4&77.2&91.2&74.1&79.1\\
\bottomrule
  \end{tabular}

  \label{tab:roberta-large result}
\end{table}
For full fine-tuning of RoBERTa-large, GaNsZO averages 81.5 over six tasks, compared with 80.5 for MeZO and 78.2 for HiZOO (Table~\ref{tab:roberta-large result}). Table~\ref{tab:hyperparameter_roberta} gives the search grids.

We include the nonlinear transformations of the prediction head in $h$. Only the final affine classifier and cross-entropy enter $g_t$, making the curvature nonnegative in the chosen representation.

\begin{table}[!htb]
\centering
\caption{RoBERTa-large grids with batch size 64 and zero weight decay. Full fine-tuning uses $\alpha_{\rm HiZOO}\in\{10^{-7},10^{-8}\}$ and $\alpha_{\rm EMA}=0.9$. Prefix tuning uses five tokens and LoRA uses $(r,\alpha)=(8,16)$.}
\label{tab:hyperparameter_roberta}
\small
\begin{tabular}{@{}lccc@{}}
\toprule
 & \multicolumn{2}{c}{Learning rate} & \\
\cmidrule(lr){2-3}
Setting & MeZO and HiZOO & GaNsZO & $\mu$\\
\midrule
Full   & $\{10^{-5},10^{-6},10^{-7}\}$ & $\{10^{-2},10^{-3}\}$ & $10^{-3}$\\
Prefix & $\{10^{-2},5\cdot10^{-3},10^{-3}\}$ & $\{10^{-2},10^{-3}\}$ & $10^{-1}$\\
LoRA   & $\{10^{-4},5\cdot10^{-5},10^{-5}\}$ & $\{10^{-2},10^{-3}\}$ & $10^{-2}$\\
\bottomrule
\end{tabular}
\end{table}

\FloatBarrier

\begin{table}[!tb]
\centering
\caption{OPT-1.3B scores for two implementations with sampling seed 0.}
\label{tab:gh_choice}
\resizebox{\textwidth}{!}{
\begin{tabular}{lccccccccccc}
\toprule
Method & SST-2 & RTE & CB & BoolQ & WSC & WiC & MultiRC & COPA & ReCoRD & DROP & AVG \\
\midrule
GaNsZO (Logits) & 90.0 & 62.1 & 69.6 & 64.1 & 59.6 & 55.7 & 59.2 & 76.0 & 72.7 & 25.1 & 63.4 \\
GaNsZO          & 90.6 & 63.1 & 69.6 & 65.7 & 58.7 & 58.5 & 59.2 & 77.0 & 72.2 & 25.4 & 64.0 \\
\bottomrule
\end{tabular}
}
\end{table}

\subsection{Hidden-State and Logit Differences}\label{app:readout}
Write $h_+=h(\boldsymbol\theta_t+\mu\mathbf z)$, $W_+=W_t+\mu Z_W$ and $b_+=b_t+\mu z_b$. Both OPT and Llama use bias-free heads. For the two forward passes, we have for every $\mu>0$
\[
 \frac{u_+-u_t}{\mu}=v+R,\qquad
 v=W_t\Delta\mathbf o_t,\qquad R=Z_W h_++z_b .
\]
Let $r=\nabla\ell(u_t)$ and $H=\nabla^2\ell(u_t)$. The hidden-state implementation gives $\phi_h=r^\top v$ and $\hat\sigma_h=v^\top Hv$. The logits implementation uses $v+R$, giving
\[
 \phi_u-\phi_h=r^\top R,\qquad \hat\sigma_u-\hat\sigma_h=2v^\top HR+R^\top HR .
\]
A fixed head gives identical slopes and curvatures in exact arithmetic, even at finite $\mu$. To see the effect of moving the head, take equal binary class probabilities under cross-entropy with class 1 correct. If $v_1-v_2=1$, then $(\phi_h,\hat\sigma_h)=(-1/2,1/4)$. If the head contributes $R_1-R_2=1$, then $(\phi_u,\hat\sigma_u)=(-1,1)$.

OPT ties $W$ to the input embedding. We perturb the shared parameter once, so $h_+$ already reflects its input-side effect. Llama has a separate head. In either case $Z_W h_+$ can persist as $\mu\to0$. Define $A=W_tJ_h$ and $C\mathbf z=Z_W h_t+z_b$. The hidden-state and full logit Gauss-Newton matrices are
\[
 G_h=A^\top H A,\qquad G_u=(A+C)^\top H(A+C).
\]
The corresponding first-order vectors are $A^\top r$ and $\nabla L=(A+C)^\top r$. Appendix~\ref{appendix: more discussions} specializes these formulas to classification.

Table~\ref{tab:gh_choice} gives means of 64.0 for hidden states and 63.4 for logits. With one run per variant and both estimates subject to change, this comparison cannot isolate a curvature effect. We use hidden states for their smaller footprint. On MultiRC they save 0.61--2.36~GiB across the four models in Table~\ref{tab:logits}.

\begin{table}[!htb]
  \centering
  \caption{Peak GPU memory on MultiRC at batch size one using logit or hidden-state differences.}

  \makebox[\textwidth][c]{%
  \begin{tabular}{lcccc}
    \toprule
     \textbf{Model}
    & \textbf{OPT-1.3B} & \textbf{OPT-2.7B} & \textbf{OPT-6.7B} & \textbf{Llama3.1-8B} \\
    \midrule
       GaNsZO (Logits) & 5.50 GiB & 8.22 GiB & 16.57 GiB & 24.24 GiB \\
       GaNsZO          & 4.40 GiB & 7.38 GiB & 15.96 GiB & 21.88 GiB \\
    \bottomrule
  \end{tabular}
  }
  \label{tab:logits}
\end{table}

\FloatBarrier
\subsection{Implementation and Memory Use}
\label{appendix: subsec memory computation overhead}
\paragraph{Numerator and units.}
In the single-direction implementation, the stored difference is $o=h_+-h_t$. We use $\nabla g_t(h_t)^\top o=\mu\phi_t$ as the numerator and $o^\top\nabla^2g_t(h_t)o/\mu=\mu\hat\sigma_t$ as the curvature input. For fixed $\mu$, the stored EMA $d_{t+1}=\mu\sigma_{t+1}$ gives the same ratio $\mu\phi_t/d_{t+1}=\phi_t/\sigma_{t+1}$. The code initializes $d_0=1$, hence $\sigma_0=1/\mu$ in these units. Algorithm~\ref{alg:GaNsZO} uses $\sigma_0=1$ for the loss difference. The directional-derivative analysis holds the normalized initial value fixed. Each parameter tensor has a copy of the same EMA. The implementation divides by it directly without clipping, damping or skipping steps.

In the FP16 runs, we sample perturbations in the parameter precision. We form hidden-state differences and inner products without explicitly casting to higher precision. Both passes use evaluation mode to disable dropout.

\paragraph{Temporary memory.}
For batch size $b$, sequence length $s$, hidden dimension $d_h$ and vocabulary size $v$, caching hidden states costs $O(bsd_h)$ and full-batch logits cost $O(bsv)$.

On COPA, ReCoRD and DROP we score the gold completion by token-level cross-entropy. We mask the prompt and padding, then divide the summed loss by the number of scored tokens in the batch. After restoring the parameters, we recompute the head and loss in chunks of $k=4$ examples for $b=16$, reducing the differentiation workspace to $O(ksv)$. Both transformer passes use the full batch.

Each chunk contributes its gradient and Hessian-vector product divided by the same full-batch token count. We combine the contributions before making one update. The other seven tasks use a mean over questions and keep each question's candidates together. Appendix~\ref{app:batch} treats the two weighting rules separately. Appendix~\ref{appendix: more discussions} gives the candidate loss.

For Llama on WiC, peak memory is the sum of the model parameters and the larger phase measurement, $14.96+7.86=22.82$~GiB (Table~\ref{tab:outer-loss-memory}). Computing curvature takes 0.11 of the 0.85 seconds per update (Table~\ref{tab:outer-loss-time}).

\begin{table*}[!htb]
    \centering
    \caption{Memory by phase. Forward and Autograd exclude model parameters. The peak includes the parameters and the larger of the two phase measurements. The hidden-state and logit columns describe individual tensors.}
    \label{tab:outer-loss-memory}
    \resizebox{\textwidth}{!}{
    \begin{tabular}{lcccccc}
        \toprule
        Model & Parameter & Last hidden state & Logits & Forward & Autograd & Peak \\
        \midrule
        OPT (SST-2)   & 2.45 GiB  & 8 MiB  & 200 MiB & 2.13 GiB & 2.59 GiB & 5.04 GiB \\
        Llama (SST-2) & 14.96 GiB & 18 MiB & 558 MiB & 5.69 GiB & 6.40 GiB & 21.36 GiB \\
        OPT (WiC)     & 2.45 GiB  & 10 MiB & 251 MiB & 2.88 GiB & 2.96 GiB & 5.41 GiB \\
        Llama (WiC)   & 14.96 GiB & 20 MiB & 620 MiB & 5.69 GiB & 7.86 GiB & 22.82 GiB \\
        \bottomrule
    \end{tabular}
    }
\end{table*}

\begin{table*}[!htb]
    \centering
    \caption{GaNsZO timings recorded separately from those in Table~\ref{tab:wallclock}. The curvature calculation uses cached hidden states. The three parameter operations perturb, restore and update the weights. The components may not sum to the total because we round to two decimal places.}
    \label{tab:outer-loss-time}
    \resizebox{\textwidth}{!}{
    \begin{tabular}{lcccc}
        \toprule
        Model & Two forward passes & Curvature & Parameter operations & Total per update \\
        \midrule
        OPT (SST-2)   & 0.13 s & 0.02 s & 0.01 s & 0.16 s \\
        Llama (SST-2) & 0.62 s & 0.11 s & 0.01 s & 0.74 s \\
        OPT (WiC)     & 0.15 s & 0.02 s & 0.01 s & 0.18 s \\
        Llama (WiC)   & 0.71 s & 0.11 s & 0.02 s & 0.85 s \\
        \bottomrule
    \end{tabular}
    }
\end{table*}

\subsection{Estimated Time to a Common Loss Threshold}
\label{appendix:wallclock ttt}

We log the mean training loss of each ten-update block. After discarding zero entries, we smooth each curve with a centered average of 101 observations (1,010 updates without gaps), shortening the window at the ends. We convert each logged epoch $e$ to a step count $s=20{,}000\,e/e_{\max}$, where $e_{\max}$ is the largest final epoch across the three methods for that model and task. The target is MeZO's final smoothed training loss. For each method, including MeZO, we linearly interpolate the first crossing of this threshold. The centered window uses future observations, so we estimate crossing times offline.

To estimate time to target (Tables~\ref{tab:ttt-opt} and~\ref{tab:ttt-llama}), we multiply the crossing step by the measured seconds per update, excluding development evaluations. The loss curves use a common sampling seed, batch size 16 and $\mu=10^{-3}$. Step timings use batch size 16 except where marked in Table~\ref{tab:ttt-llama}.

\begin{table}[!htb]
\centering
\caption{OPT-1.3B. Estimated seconds to target and measured seconds per update. Speedup compares HiZOO with GaNsZO.}
\label{tab:ttt-opt}
\resizebox{\textwidth}{!}{%
\begin{tabular}{lcccccccccc}
\toprule
Method & SST-2 & RTE & CB & BoolQ & WSC & WiC & MultiRC & COPA & ReCoRD & DROP \\
\midrule
MeZO            & 2921 & 5905 & 8188 & 9022 & 4200 & 1332 & 14725 & 2216 & 4918 & 11703 \\
HiZOO           & 4488 & 6317 & 13489 & 10918 & 4518 & 1748 & 6468 & 3932 & 5052 & 18363 \\
\textbf{GaNsZO} & \textbf{729} & \textbf{956} & \textbf{2334} & \textbf{1800} & \textbf{272} & \textbf{197} & \textbf{941} & \textbf{1180} & \textbf{1105} & \textbf{7312} \\
\midrule
\textit{Speedup vs.\ HiZOO} & 6.2$\times$ & 6.6$\times$ & 5.8$\times$ & 6.1$\times$ & 16.6$\times$ & 8.9$\times$ & 6.9$\times$ & 3.3$\times$ & 4.6$\times$ & 2.5$\times$ \\
\midrule
\multicolumn{11}{l}{\textit{Seconds per update}}\\
MeZO    & 0.15 & 0.31 & 0.42 & 0.47 & 0.21 & 0.17 & 1.07 & 0.12 & 0.32 & 0.62 \\
HiZOO   & 0.30 & 0.63 & 0.84 & 0.95 & 0.43 & 0.34 & 2.14 & 0.25 & 0.64 & 1.24 \\
GaNsZO  & 0.16 & 0.36 & 0.49 & 0.55 & 0.24 & 0.18 & 1.22 & 0.13 & 0.36 & 0.70 \\
\bottomrule
\end{tabular}%
}
\end{table}

\begin{table}[!htb]
\centering
\caption{Llama-3.1-8B. Estimated seconds to target and measured seconds per update. Speedup compares HiZOO-L with GaNsZO.}
\label{tab:ttt-llama}
\resizebox{\textwidth}{!}{%
\begin{tabular}{lcccccccccc}
\toprule
Method & SST-2 & RTE & CB$^*$ & BoolQ$^*$ & WSC & WiC & MultiRC$^*$ & COPA & ReCoRD & DROP$^*$ \\
\midrule
MeZO            & 13941 & 29332 & 22978 & 24457 & 21354 & 16988 & 26200 & 10334 & 25022 & 26826 \\
HiZOO-L         & 27646 & 23687 & 37081 & 30275 & $\dagger$ & 5927 & 44617 & $\dagger$ & 20597 & 22046 \\
\textbf{GaNsZO} & \textbf{4774} & \textbf{3608} & \textbf{9630} & \textbf{11382} & \textbf{1326} & \textbf{445} & \textbf{6287} & \textbf{8369} & \textbf{9507} & \textbf{10582} \\
\midrule
\textit{Speedup vs.\ HiZOO-L} & 5.8$\times$ & 6.6$\times$ & 3.9$\times$ & 2.7$\times$ & --- & 13.3$\times$ & 7.1$\times$ & --- & 2.2$\times$ & 2.1$\times$ \\
\midrule
\multicolumn{11}{l}{\textit{Seconds per update}}\\
MeZO    & 0.73 & 1.51 & 1.17 & 1.26 & 1.07 & 0.85 & 1.31 & 0.56 & 1.45 & 1.36 \\
HiZOO-L & 1.62 & 3.13 & 2.47 & 2.61 & 2.25 & 1.80 & 2.75 & 1.33 & 3.02 & 2.78 \\
GaNsZO  & 0.73 & 1.64 & 1.23 & 1.32 & 1.11 & 0.85 & 1.41 & 0.56 & 1.61 & 1.44 \\
\bottomrule
\end{tabular}%
}
\vspace{2pt}
\par\smallskip
\begin{minipage}{\linewidth}\footnotesize
$^*$ To limit GPU memory use, we time all methods at batch size 8 on CB, BoolQ and DROP and 4 on MultiRC, while the loss curves use 16.\\
$\dagger$ HiZOO-L did not reach MeZO's target loss on WSC or COPA within 20,000 updates.
\end{minipage}
\end{table}

We take the geometric mean of paired time ratios. On OPT the speedups are $5.95\times$ over HiZOO and $4.99\times$ over MeZO across ten tasks. On Llama the speedups are $4.49\times$ over HiZOO-L on eight tasks and $4.38\times$ over MeZO on ten. The four HiZOO-L pairs with batch size 16 throughout (SST-2, RTE, WiC and ReCoRD) give $5.76\times$. This subset also differs in task composition.

\FloatBarrier
\begin{figure}[tb]
    \centering
    \begin{subfigure}[tb]{0.95\linewidth}
        \centering
    \includegraphics[width=\linewidth]{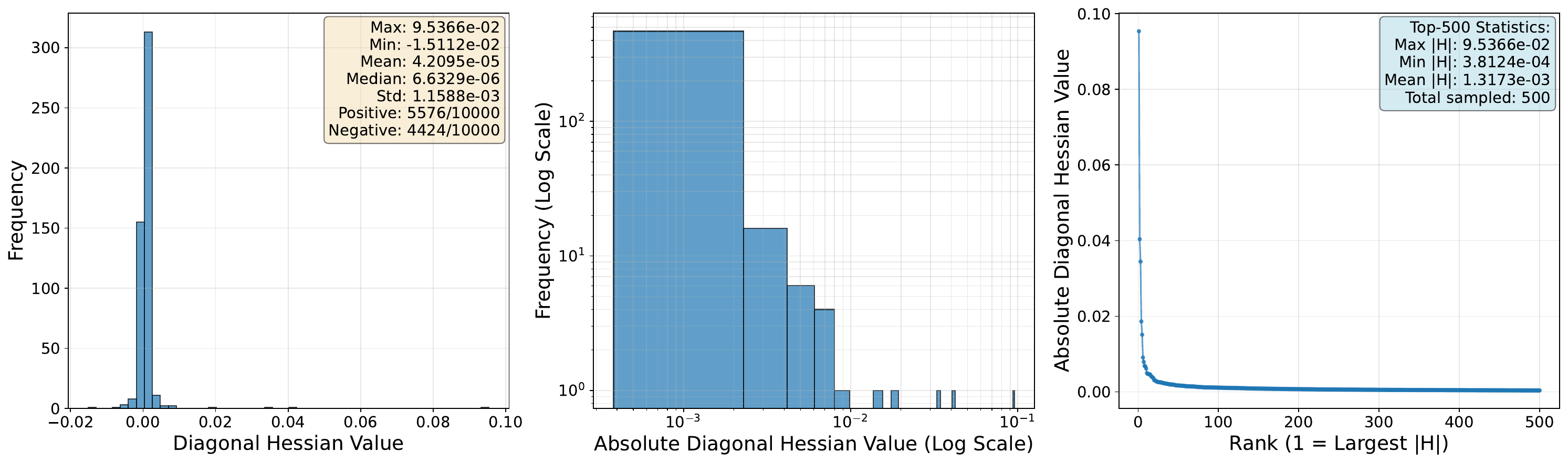}
        \caption{SST-2, at Step 220}
        \label{fig:SST2_diag_hessian}
    \end{subfigure}
    \vspace{0.6em}
    \begin{subfigure}[tb]{0.95\linewidth}
        \centering
        \includegraphics[width=\linewidth]{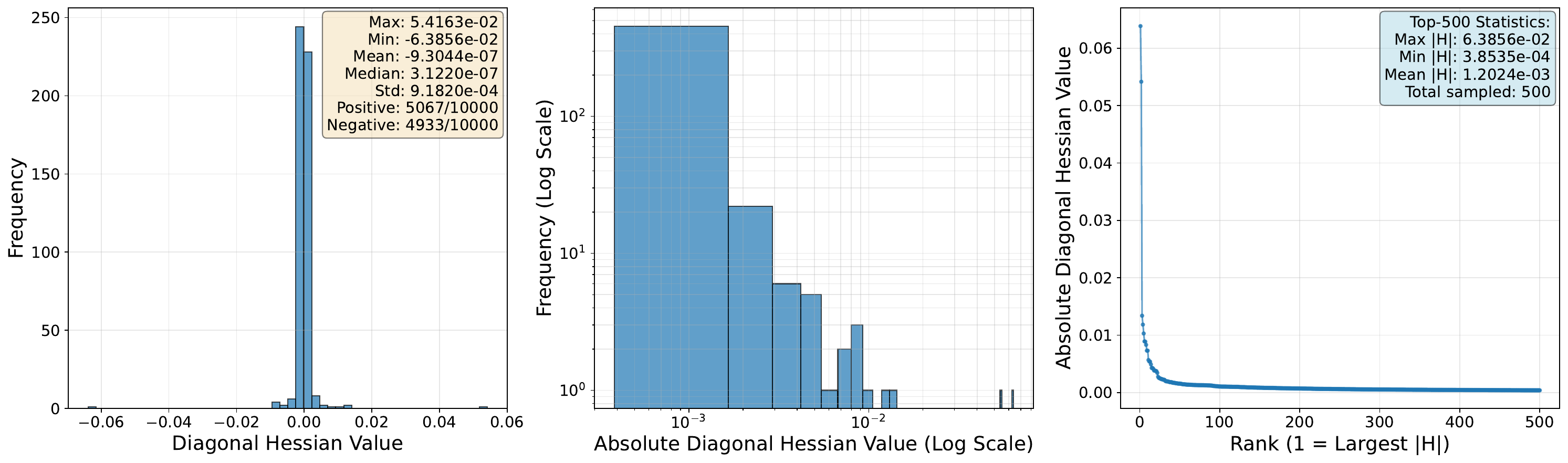}
        \caption{CB, at Step 370}
        \label{fig:CB_diag_hessian}
    \end{subfigure}

    \caption{Diagonal Hessian entries in the seventh-layer key projection of OPT-1.3B. Each row shows, from left to right, the signed entries, their magnitudes on a log scale and the 500 largest magnitudes among 10,000 sampled coordinates.}
    \label{fig:diag hessian}
\end{figure}

\subsection{Diagonal Hessian Entries}
\label{app subsec hessian and gn}

Figure~\ref{fig:diag hessian} extends the query projection measurements of Section~\ref{subsec: revisit hizoo} to the key projection. We sample coordinates uniformly and compute second derivatives on a fixed mini-batch by automatic differentiation. Most entries are close to zero.

These coordinate measurements describe the diagonal of the loss Hessian. The denominator in GaNsZO depends on a different quantity, the curvature along the sampled direction.

\subsection{Curvature during Training}
\label{app subsec:ablation}
Table~\ref{tab:tails} summarizes six full fine-tuning runs with dense Gaussian directions, 20,000 updates each, batch size 16, $\eta=10^{-2}$, $\mu=10^{-3}$, sampling seed 0 and training seed 42. We recorded both scalars at every update, including the $\alpha=0.9$ trajectory in Figure~\ref{fig:sigma}. All 120,000 pairs were finite and strictly positive, including the runs without smoothing. The stepsize condition in Theorem~\ref{thm:GaNsZO} depends on a uniform inverse moment bound across batches and histories (Assumption~\ref{as:inverse}), which these observations alone cannot establish.

\begin{table}[!htb]
\centering
\caption{Minimum and first percentile (P1) of the current curvature and the denominator used for the update. Values are shown in units of $10^3$.}
\label{tab:tails}
\small
\begin{tabular}{llcrrrr}
\toprule
& & & \multicolumn{2}{c}{Current $\hat\sigma_t$} & \multicolumn{2}{c}{EMA $\sigma_{t+1}$}\\
\cmidrule(lr){4-5}\cmidrule(lr){6-7}
Model & Task & $\alpha$ & Min & P1 & Min & P1 \\
\midrule
OPT-1.3B & SST-2 & 0.9 & 1.202 & 3.982 & 2.457 & 6.351\\
 & & 1 & 0.927 & 4.508 & 0.927 & 4.508\\
Llama-3.1-8B & SST-2 & 0.9 & 1.845 & 8.250 & 2.441 & 11.015\\
 & & 1 & 1.827 & 8.930 & 1.827 & 8.930\\
OPT-1.3B & DROP & 0.9 & 25.625 & 42.593 & 31.625 & 45.781\\
 & & 1 & 26.359 & 42.594 & 26.359 & 42.594\\
\bottomrule
\end{tabular}
\end{table}

In a separate comparison, Table~\ref{tab:eff-step-var} reports the temporal variance of $\eta/\sigma_t$ after $t$ completed updates and of the HiZOO statistic (with $\alpha_1=10^{-6}$ or $\alpha_2=10^{-8}$) $m_t=\mathrm{mean}_i(\eta/D_{t,ii})$. Strong smoothing can keep $m_t$ nearly constant even when the loss changes.

\begin{table*}[!htb]
    \centering
    \caption{Temporal variance of the GaNsZO stepsize and the HiZOO inverse-diagonal statistic at two smoothing weights. The last columns use single coordinates.}
    \label{tab:eff-step-var}
    \resizebox{\textwidth}{!}{
    \begin{tabular}{lccccc}
        \toprule
        Model & GaNsZO var$(\eta/\sigma_t)$ & HiZOO var$(m_t)$, $\alpha_1$ & HiZOO var$(m_t)$, $\alpha_2$ & Coord. 1 ($\alpha_1$) & Coord. 2 ($\alpha_2$) \\
        \midrule
        OPT-1.3B & $3.6\times10^{-14}$ & $5.7\times10^{-14}$ & $4.8\times10^{-44}$ & $1.5\times10^{-13}$ & $9.9\times10^{-15}$ \\
        Llama3.1-8B & $1.1\times10^{-14}$ & $3.4\times10^{-14}$ & $3.2\times10^{-16}$ & $1.5\times10^{-14}$ & $7.8\times10^{-15}$ \\
        \bottomrule
    \end{tabular}
    }
\end{table*}

\FloatBarrier
\section{Proofs} \label{app:proofs}

\subsection{Mini-batch Convergence of GaNsZO}\label{app:batch}
Let $L=\mathbb E_i L_i$, where an example can be a complete multiple-choice question. Condition on the history $\mathcal F_t$ before drawing a fresh batch $\mathcal B$ of $B$ i.i.d.\ examples and an independent $\mathbf z\sim\mathcal N(0,I_d)$. Write $\mathbb E_t$ for conditional expectation. At $\boldsymbol\theta_t$ let $g_{i,t}$ use the base output head as in Section~\ref{subsec: gauss-newton stepsized zo}, and set
\[
 p_i=\nabla L_i,\qquad p=\nabla L,\qquad
 G_i=J_{h_i}^{\top}\nabla^2 g_{i,t}(h_i)J_{h_i},\qquad Q_i=G_i/S .
\]
A bar denotes an equal-weight batch average. The vector $p_i$ includes all derivatives of the sample loss, including the direct output-head term. We use the matrices $G_i$ only through the assumptions below.

\begin{assumption}[Loss curvature]\label{as:loss}
The loss is twice continuously differentiable, bounded below and $L_1$-smooth, with $L_1>0$ and $\deff\ge1$. At every step there is an $\mathcal F_t$-measurable $0\preceq M_t\preceq L_1 I_d$ with $\trace M_t\le S=\deff L_1$ such that $-M_t\preceq\nabla^2 L(\boldsymbol\theta)\preceq M_t$ along the entire update segment almost surely.
\end{assumption}
\begin{assumption}[Sampling]\label{as:sampling}
We have $\mathbb E_t p_i=p$, $\mathbb E_t\|p_i-p\|^2\le\nu^2$, $Q_i\succeq0$ and $\trace(\mathbb E_t Q_i)\le1$. For an independent copy $i'$ assume $\tfrac12\mathbb E_t\|Q_i-Q_{i'}\|_*^2\le \tau^2$, where $\|\cdot\|_*$ denotes the nuclear norm.
\end{assumption}
\begin{assumption}[Directional curvature]\label{as:inverse}
For almost every batch, $q=\mathbf z^\top\bar Q\mathbf z$ satisfies $\mathbb E_{\mathbf z}q^{-2}\le K$ uniformly in the history, with $K\ge1$. The initial values are deterministic and $0<\sigma_0/S\le C_0$.
\end{assumption}

Rapid eigenvalue decay allows a small trace bound. For example, $\lambda_j(M_t)\le L_1 j^{-r}$ with $r>1$ gives $\trace M_t\le L_1(1+1/(r-1))$. Studies of curvature in neural networks motivate such trace bounds \citep{tang2025investigating,liang2026blessing}. Assumption~\ref{as:loss} concerns both signs of the loss Hessian throughout the step.

The two trace bounds allow the Gauss-Newton matrix and the loss Hessian to have different eigenspaces. For instance, $\trace Q_i\le C_Q$ implies $\tau\le\sqrt{2}C_Q$. A sufficient condition for the inverse moment bound in Assumption~\ref{as:inverse} is $\trace\bar Q=b\ge b_0>0$ and $b/\|\bar Q\|_{\mathrm{op}}\ge r>4$. Indeed, applying concavity of $\log(1+2u x)$ on $[0,b/r]$ to the eigenvalues gives
\[
 \mathbb E_{\mathbf z}e^{-u q}=\det(I+2u\bar Q)^{-1/2}
 \le (1+2ub/r)^{-r/2}.
\]
Integrating against $u\,du$ gives $K=r^2/[b_0^2(r-2)(r-4)]$. Conversely, Jensen's inequality requires $b\ge K^{-1/2}$. Rank at most four precludes a finite second inverse moment, since $q$ is then bounded above by a multiple of a chi-square variable with at most four degrees of freedom. Thus positive semidefiniteness alone does not suffice.

\paragraph{Normalized update.}
Let $\beta=1-\alpha$, $s_t=\sigma_t/S$, $w=w_t=\beta s_t+\alpha$ and $a=\mathbf z^\top\bar p$. In the directional-derivative limit the recursion in Algorithm~\ref{alg:GaNsZO} is
\begin{equation}\label{eq:normalized}
 D=\beta s_t+\alpha q,\qquad s_{t+1}=D,\qquad
 \boldsymbol\theta_{t+1}=\boldsymbol\theta_t-\frac{\eta}{S}\frac{a\mathbf z}{D}.
\end{equation}
In Eq.~\eqref{eq:normalized}, both $a$ and $D$ depend on $\mathbf z$ and $\mathcal B$. Dependence between a stochastic gradient and its stepsize also arises in stochastic Polyak stepsizes \citep{orvieto2022dynamics} and in stochastic preconditioning \citep{nayak2026correcting}.

To analyze descent, we split the expected inner product exactly as
\[
 \mathbb E_t\frac{(p^\top\mathbf z)a}{D}
 =\mathbb E_t\frac{(p^\top\mathbf z)^2}{D}+p^\top b_t,\qquad
 b_t=\mathbb E_t\frac{\mathbf z\mathbf z^\top(\bar p-p)}{D}.
\]
We keep the random denominator in the first term and use a single-example replacement to bound the second.

\begin{lemma}[Effect of sharing the batch]\label{lem:coupling}
Under Assumptions~\ref{as:sampling} and~\ref{as:inverse},
\[
 \|b_t\|\le 3K\alpha\nu\tau/(B w^2),\qquad
 \mathbb E_t[(\mathbf z^\top p)^2/D]\ge\|p\|^2/(3w).
\]
\end{lemma}
\noindent\textbf{Proof.}
Condition on the examples. Since $D/w$ is a convex combination of $1$ and $q$, $\mathbb E_{\mathbf z}D^{-2}\le K/w^2$. For $A\succeq0$, a fixed vector $u$ and $j=1,2$, we use
\begin{equation}\label{eq:tilted}
 \mathbb E_{\mathbf z}\frac{(u^\top\mathbf z)^2(\mathbf z^\top A\mathbf z)}{D^j}
 \le \frac{3K^{j/2}}{w^j}\|u\|^2\trace A .
\end{equation}
Indeed, write $D^{-j}=\int_0^\infty x^{j-1}e^{-xD}\,dx$. After normalization, weighting the Gaussian density by $e^{-xD}$ gives covariance $P=(I+2x\alpha\bar Q)^{-1}\preceq I$. Its fourth moment in the numerator is $(u^\top Pu)\trace(AP)+2u^\top PAPu\le3\|u\|^2\trace A$. Integrating proves Eq.~\eqref{eq:tilted}.

For each position $i$ in the batch, let $D^{(i)}$ use an independent replacement $i'$ at that position, with the same direction. Since $\mathbb E_t[\mathbf z\mathbf z^\top(p_i-p)/D^{(i)}]=0$, subtracting this term and averaging over the exchange of $i,i'$ gives the identity
\begin{equation}\label{eq:replacement}
 b_t=-\frac{\alpha}{2B^2}\sum_{i=1}^B
 \mathbb E_t\frac{\mathbf z\mathbf z^\top(p_i-p_{i'})
       \big(\mathbf z^\top(Q_i-Q_{i'})\mathbf z\big)}{D D^{(i)}} .
\end{equation}
Project Eq.~\eqref{eq:replacement} onto a unit vector and bound the absolute quadratic form by that of $|Q_i-Q_{i'}|$, formed by taking absolute eigenvalues. Apply Cauchy--Schwarz to the two linear forms divided by their respective denominators and use Eq.~\eqref{eq:tilted} with $j=2$. The remaining expectation of $\|p_i-p_{i'}\|\|Q_i-Q_{i'}\|_*$ is at most $2\nu\tau$. For the second claim, the Gaussian fourth moment gives $\mathbb E_t[(\mathbf z^\top p)^2D]\le(\beta s_t+3\alpha)\|p\|^2$. Cauchy--Schwarz applied to $(\mathbf z^\top p)/\sqrt D$ and $(\mathbf z^\top p)\sqrt D$ yields the result.
\hfill\BlackBox

\paragraph{Proof of Theorem~\ref{thm:GaNsZO}.}
Write $u_t=\|\nabla L(\boldsymbol\theta_t)\|$, $m=\mathbf z^\top M_t\mathbf z/S$ and $V=\nu^2/B$. Below, $C$ denotes a positive constant that may change from line to line and depends only on $K,C_0$. Since $\mathbb E_t\|\bar p\|^2\le u_t^2+V$, Eq.~\eqref{eq:tilted} gives
\begin{equation}\label{eq:cost}
 \mathbb E_t[m a^2/D^j]\le 3K(u_t^2+V)/w^j,\qquad j=1,2 .
\end{equation}
Taylor's inequality along the update, followed by Lemma~\ref{lem:coupling}, gives
\begin{align}
 \frac{S}{\eta}\mathbb E_t[L(\boldsymbol\theta_{t+1})-L(\boldsymbol\theta_t)]
 &\le -\frac{u_t^2}{3w}+u_t\|b_t\|+\frac{\eta}{2}\mathbb E_t[m a^2/D^2]\notag\\
 &\le -\frac{u_t^2}{6w}+C\left(\frac{\eta V}{w^2}+
             \frac{\alpha^2\nu^2\tau^2}{B^2w^3}\right).
 \label{eq:descent}
\end{align}
Here we use $u_t\|b_t\|\le u_t^2/(12w)+3w\|b_t\|^2$, $w\ge\alpha$ and take $c=1/(36K)$ in the stepsize condition.

\emph{Inverse moments of the EMA.} Put $H_j=T^{-1}\sum_{t<T}\mathbb E w_t^{-j}$. In the expansion
\[
 w_t=\beta^{t+1}s_0+\alpha+\alpha\sum_{i=0}^{t-1}\beta^{t-i}q_i ,
\]
the terms following the initialization have total weight $a_t=1-\beta^{t+1}$. Divide these terms by $a_t$ to obtain a convex average $W$ of $1$ and past curvatures. If $\alpha/a_t\ge1/4$, then $W^{-3}\le64$. Otherwise every weight is below $1/4$. Arrange the curvatures chronologically with the constant last and split after the first partial sum reaching $1/4$. Both groups have weight at least $1/4$. Their normalized averages $X,Y$ satisfy $W\ge\sqrt{XY}/2$. By convexity and iterated conditioning, $\mathbb E X^{-2}\le K$ and $\mathbb E[Y^{-2}\mid\mathcal F_{\rm split}]\le K$, where the history at the split includes $X$. Hence $\mathbb E W^{-3}\le8K^{3/2}$. Since $a_t\ge(1-e^{-1})\min\{1,(t+1)\alpha\}$, we obtain
\begin{equation}\label{eq:history}
 H_3\le C(1+1/(T\alpha^3)).
\end{equation}
Thus $H_1,H_2,H_3\le C$ for $T\ge\alpha^{-3}$. If $s_0$ has a fixed positive lower bound, the same conclusion holds for all $T$, by retaining the initial term when $a_t<1/2$.

\emph{Uniform sampling of the output.} Summing Eq.~\eqref{eq:descent} bounds $A=T^{-1}\sum_{t<T}\mathbb E[u_t^2/w_t]$ by the right-hand side of Eq.~\eqref{eq:main-rate} up to constants. To obtain a uniform iterate, we account for the dependence of $u_t$ on $w_t$. Set $U_t=w_t u_t^2$. The Hessian averaged along the step has the form $\bar H=M_t^{1/2}P M_t^{1/2}$ with $\|P\|_{\rm op}\le1$ by Assumption~\ref{as:loss} (restrict to the range of $M_t$). Hence $\bar H^2\preceq S M_t$ and
\[
 \|\nabla L(\boldsymbol\theta_{t+1})-p\|^2
 \le\eta^2 m a^2/D^2 .
\]
Using $w_{t+1}=\beta D+\alpha$, Eq.~\eqref{eq:cost} bounds the conditional expectation of this squared change times $w_{t+1}$ by $C\eta^2(u_t^2+V)/w$. Since $\mathbb E_t w_{t+1}\le\beta w+\alpha$, Young's inequality with parameter $\alpha/2$ gives
\[
 \mathbb E_t U_{t+1}
 \le (1-\alpha/2)U_t+\tfrac32\alpha u_t^2+
        C\eta^2(u_t^2+V)/(\alpha w).
\]
Write $P_T=T^{-1}\sum_{t<T}\mathbb E u_t^2$. Summing and using $1\le w/6+3/(2w)$ yields
\[
 P_T\le\frac{1}{6T}\sum_{t<T}\mathbb E U_t+\tfrac32 A
 \le\frac{U_0}{3\alpha T}+\tfrac12 P_T+\tfrac32 A+
        C\frac{\eta^2}{\alpha^2}(A+VH_1).
\]
Use $u_0^2\le2L_1\Delta$, $L_1\le S$, $\eta^2/\alpha^2\le\eta$ and absorb $P_T/2$ to obtain Eq.~\eqref{eq:main-rate}.\hfill\BlackBox

\paragraph{Choice of parameters.}
To obtain $\mathbb E\|\nabla L(\boldsymbol\theta_R)\|^2\le\epsilon^2$, take
\[
 \alpha=c_1\min\{1,B\epsilon/(\nu\tau)\},\qquad
 \eta=c_2\min\{\alpha^2,B\epsilon^2/\nu^2\},
\]
where $c_1,c_2>0$ are sufficiently small constants independent of $\epsilon$ and a ratio with zero denominator is interpreted as infinity. Substitution into Eq.~\eqref{eq:main-rate} gives a sufficient iteration count of order
\begin{equation}\label{eq:complexity}
 \alpha^{-3}+\deff L_1\Delta\left(\frac{1}{\epsilon^2}
 +\frac{\nu^2}{B\epsilon^4}+\frac{\nu^2\tau^2}{B^2\epsilon^4}\right).
\end{equation}
The first term accounts for initialization as in Eq.~\eqref{eq:history}. For bounded $\tau$ the last term is absorbed by the usual stochastic term. The dependence on $\deff$ in Eq.~\eqref{eq:complexity} holds with $K,C_0,\nu,\tau$ fixed. Alternatively, if $\mathbb E[p_i\mid Q_i,\mathcal F_t]=p$, conditioning on all the $Q_i$ and $\mathbf z$ gives $b_t=0$. In this case the last term of Eq.~\eqref{eq:main-rate} vanishes and any fixed $\alpha\in(0,1]$ suffices with the above choice of $\eta$.

\paragraph{A variant with bounded history.}
If the incoming $s_t$ is clipped to $[\ell,u]$ with $0<\ell\le1\le u$ before forming $D$, Eq.~\eqref{eq:main-rate} holds for all $T$ and $\beta>0$ with $K=(u/(\beta\ell))^2$ in place of Assumption~\ref{as:inverse}. Indeed, $D\ge\beta\ell$ and $w\in[\ell,u]$, so the unweighted fourth moment implies Eq.~\eqref{eq:tilted} directly and $P_T\le uA$. This argument also applies to independent Rademacher coordinates, for which the fourth moment of two squared linear forms is bounded by the Gaussian one. The constants here depend on $\ell,u,\beta$. Algorithm~\ref{alg:GaNsZO} uses the unclipped recursion.

\paragraph{The projected numerator.}
For the hidden-state update at $\mu=0$, set $f_i=J_{h_i}^\top\nabla g_{i,t}(h_i)$, $f=\mathbb E_t f_i$ and $a=\mathbf z^\top\bar f$. Let $\nu_f^2$ bound $\mathbb E_t\|f_i-f\|^2$. Retain the conditions of Theorem~\ref{thm:GaNsZO} on the loss, sampling, curvature and stepsizes. Let $P$ project orthogonally onto a fixed set of parameter coordinates containing the direct output derivative, so $P^\perp f_i=P^\perp p_i$ for $P^\perp=I-P$.

\emph{Separate head.} If $Pf_i=0$ and $PQ_i=0$ for every example, then
\[
 \mathbb E\|P^\perp\nabla L(\boldsymbol\theta_R)\|^2
 \le C\left(\frac{S\Delta}{\eta T}+\frac{\eta\nu_f^2}{B}
       +\frac{\alpha^2\nu_f^2\tau^2}{B^2}\right).
\]
Indeed, conditional on the batch and $P^\perp\mathbf z$, the ratio $a/D$ is independent of $P\mathbf z$. Hence $\mathbb E_t[(Pp)^\top\mathbf z\,a/D]=0$. For the complementary block, Lemma~\ref{lem:coupling} applies with $f_i$ centered at $f=P^\perp p$. Equation~\eqref{eq:cost} still controls the \emph{full} step, including random movement of the head. The descent and uniform-output arguments now use $u_t=\|P^\perp p\|$, since projection cannot increase the change in gradient. This covers Llama with $P$ selecting the head and a fixed head with $P=0$ on trainable coordinates.

\emph{Tied embeddings.} Suppose $Pf_i=0$ and $PQ_i=0$ except on an event of conditional probability at most $\rho$ per example. Assume $\|f_i\|\le F$, $\|Pp\|\le R_0$ and $\|Q_i\|_{\rm op}\le M$. The preceding bound then holds with the additional term
\[
 C\big[F^2\rho^2+R_0 F(1+M)\rho\big].
\]
To see this, fix the batch, let $\bar I$ be its exceptional fraction and write $K_j=\mathbb E_{\mathbf z}[\mathbf z\mathbf z^\top/D^j]$. The Gaussian weighting in Eq.~\eqref{eq:tilted} gives $\|K_j\|_{\rm op}\le K^{j/2}/w^j$. Gaussian integration by parts gives
\[
 P K_1\bar f=\mathbb E_{\mathbf z}[D^{-1}]P\bar f-2\alpha P\bar Q K_2\bar f .
\]
One can first add a positive constant to $D$ and pass to zero using the moment bounds. Since $\|P\bar f\|\le F\bar I$, $\|P\bar Q\|_{\rm op}\le M\bar I$ and $\alpha\le w$, the expected inner product with $Pp$ has magnitude at most $CR_0F(1+M)\rho/w$. For the other block, center at $f=P^\perp p+Pf$. The extra inner product is at most $\sqrt K\,u_t F\rho/w$, absorbed by Young's inequality at cost $CF^2\rho^2/w$. In Eq.~\eqref{eq:cost}, $\mathbb E_t\|\bar f\|^2\le u_t^2+F^2\rho^2+\nu_f^2/B$. Summation using Eq.~\eqref{eq:history} gives the claim. Appendix~\ref{appendix: more discussions} identifies the exceptional event for single-token classification.

More generally, if $\|f-p\|\le\delta$, Eq.~\eqref{eq:main-rate} holds for the full gradient with $\nu_f$ in place of $\nu$ and an additional $C\delta^2$, for sufficiently small $c$. Indeed $\|K_1\|_{\rm op}\le\sqrt K/w$ bounds the change of center in descent by $\sqrt K\|p\|\delta/w$, and $\|f\|^2\le2\|p\|^2+2\delta^2$ in the step cost. The separate-head bound requires no smallness assumption on the omitted gradient.

\paragraph{Sampling distinct examples.}
For a finite classification set, sampling with replacement can repeat a single question throughout the batch. With at most three single-token candidates its curvature has rank at most two. This violates Assumption~\ref{as:inverse}. An alternative draws a fresh uniform subset of $B<N$ distinct examples from $N$ at each step, imposing Assumption~\ref{as:inverse} on these subsets. Choose $i$ uniformly inside the batch and $j$ uniformly outside. Let $D'$ use the batch with $i,j$ exchanged. Since $\bar p-p$ is $(N-B)/N$ times the difference of the inside and outside means, swap symmetry gives
\[
 b_t=-\frac{\alpha(N-B)}{2NB}\,
 \mathbb E_t\frac{\mathbf z\mathbf z^\top(p_i-p_j)
 [\mathbf z^\top(Q_i-Q_j)\mathbf z]}{DD'} .
\]
The distinct pair increases each squared-difference moment by $N/(N-1)$ relative to independent draws. Thus the bound on $\|b_t\|$ and the variance bound $\nu^2/B$ both acquire the factor $(N-B)/(N-1)$. Both vanish for $B=N$. This argument requires fresh batches and does not address dependence across steps within a shuffled epoch.

\paragraph{Token averaging.}
For i.i.d.\ draws with data-dependent token counts $n_i\ge n_{\min}>0$, let $f_i,Q_i$ be per-token means. Define $f_*=\mathbb E_t[n_i f_i]/\mathbb E_t n_i$, $x_i=n_i(f_i-f_*)$ and $U_i=n_iQ_i$. For $f_i=p_i$, $f_*$ is the gradient of $\mathbb E[n_i L_i]/\mathbb E n_i$. The batch vector differs from $f_*$ by $\bar x/\bar n$. Use $\bar U/\bar n$ in $D$ and put $A=\bar n D$. Since $\mathbb E_t x_i=0$, the exchange in Eq.~\eqref{eq:replacement} gives
\[
 \mathbb E_t\frac{\mathbf z\mathbf z^\top\bar x}{A}
 =-\frac{1}{2B^2}\sum_i\mathbb E_t
 \frac{\mathbf z\mathbf z^\top(x_i-x_{i'})
 [\beta s_t(n_i-n_{i'})+\alpha\mathbf z^\top(U_i-U_{i'})\mathbf z]}
 {A A^{(i)}} .
\]
Let $\nu_x^2=\mathbb E_t\|x_i\|^2$, $\tau_n^2=\operatorname{Var}_t(n_i)$ and $\tau_U^2=\mathbb E_t\|U_i-U_{i'}\|_*^2/2$. Assume the inverse moment bound for this weighted curvature. Using $A\ge n_{\min}D$, the bound on $K_2$ and Eq.~\eqref{eq:tilted}, we bound the norm by
\[
 \frac{3K\nu_x}{B n_{\min}^2w^2}
       \left(\beta s_t\tau_n+\alpha\tau_U\right).
\]
This bounds the coupling term only. Equal lengths recover Lemma~\ref{lem:coupling} for $f_i=p_i$.

\subsection{Forward Differences in Algorithm~\ref{alg:GaNsZO}}\label{app:finite}
At a fixed history let $a_x=[L_{\mathcal B}(\boldsymbol\theta_t+x\mathbf z)-L_{\mathcal B}(\boldsymbol\theta_t)]/x$ for the batch mean loss $L_{\mathcal B}$ and a signed scale $x$. Define
\[
 d_{i,x}=\frac{h_i(\boldsymbol\theta_t+x\mathbf z)-h_i(\boldsymbol\theta_t)}{x},
 \qquad q_x=\frac{1}{BS}\sum_{i\in\mathcal B}d_{i,x}^\top\nabla^2g_{i,t}(h_i)d_{i,x},
 \qquad D_x=\beta s_t+\alpha q_x .
\]
At $x=0$ use the continuous extensions $a_0=a$ and $q_0=q$. The algorithm uses $x=\mu$ for both the update and the next EMA value. We quantify the approximation error for the entire ratio, since both quantities depend on the forward difference.

In addition to Assumptions~\ref{as:loss}--\ref{as:inverse} along the actual trajectory, suppose $\mathbb E_t q_\mu\le1$, $\mathbb E_t q_\mu^{-2}\le K$, and $q_x\ge0$, $D_x>0$ almost surely on $[-\mu,\mu]$. For $j=1,2$, suppose $f_j(x)=a_x(w/D_x)^{j/2}$ is twice continuously differentiable there and uniformly satisfies
\[
 \sup_{|x|\le\mu}\mathbb E_t[m|f_j'(x)|^2]\le A_1^2,\qquad
 \sup_{|x|\le\mu}\mathbb E_t|f_2''(x)|^2\le A_2^2 .
\]
Then Eq.~\eqref{eq:main-rate} holds with an additional
$C(\eta\mu^2 A_1^2+\mu^4 A_2^2)$ on the right. These derivative bounds can depend on the parameter dimension.

To see this, $f_2(x;-\mathbf z)=-f_2(-x;\mathbf z)$. Hence in $\mathbb E_t[\mathbf z f_2(\mu)]$ we may replace $f_2(\mu)$ by $(f_2(\mu)+f_2(-\mu))/2$. Projecting onto any unit vector, Taylor's integral remainder and Cauchy--Schwarz give
\[
 \left\|\mathbb E_t\left[\mathbf z\left(\frac{a_\mu}{D_\mu}-\frac{a}{D}\right)\right]\right\|
 \le\frac{\mu^2 A_2}{2w}.
\]
This symmetry is used only in the analysis. Integrating $f_j'$ also gives $\mathbb E_t[m f_j(\mu)^2]\le 2\mathbb E_t[m f_j(0)^2]+2\mu^2 A_1^2$. Thus Eq.~\eqref{eq:cost} holds for the actual update with $3K$ replaced by $6K$ and $V$ by $V+\mu^2 A_1^2$. Applying Young's inequality to the additional linear term in Eq.~\eqref{eq:descent} costs $O(\mu^4 A_2^2/w)$ after combining it with $u_t\|b_t\|$. The moment assumptions on $q_\mu$ give Eq.~\eqref{eq:history} and the same bound on $\mathbb E_t w_{t+1}$. Summing as before proves the claim for a sufficiently small stepsize constant $c$.

For the projection $a_x=B^{-1}\sum_i\langle\nabla g_{i,t}(h_i),d_{i,x}\rangle$, the limit is $\mathbf z^\top\bar f$. The same error bound applies to the separate-head result in Appendix~\ref{app:batch} if the stated derivative bounds hold for this numerator and the ratio is independent of $P\mathbf z$ conditional on the batch and $P^\perp\mathbf z$ throughout the interval. The head term then vanishes at every $x$. A direct output derivative omitted at $x=0$ is separate from the finite-difference error.
\subsection{Convergence Benefit of Directional Curvature}
\label{app:directional-curvature-benefit}

We now turn to the one-dimensional minimization in Eq.~\eqref{eq:subproblem1}. For a quadratic loss, the denominator in Eq.~\eqref{eq:eta-opt1} is the exact curvature along the sampled direction. The EMA also includes curvatures along previous directions. We analyze this recursion directly, separately from the inverse moment assumption in Appendix~\ref{app:batch}.

Let $x_t=\boldsymbol\theta_t-\boldsymbol\theta^\star$ and write the loss gap as
\[
 F(x)=\tfrac12 x^\top Hx,\qquad H=\operatorname{diag}(I_n,\kappa I_m),\qquad \kappa\ge1 .
\]
Here $n,m\ge1$ are fixed. We allow a batch loss $c_t F(x)$, where $c_t$ are i.i.d., independent of the directions, with mean one and $0<c_-\le c_t\le c_+$. This includes the full loss $c_t=1$. With a linear map $\sqrt{c_t}H^{1/2}x$ and a squared loss, the Gauss-Newton matrix is $c_t H$. For independent standard Gaussian directions let $Q_t=\mathbf z_t^\top H\mathbf z_t$. The exact update of Algorithm~\ref{alg:GaNsZO} is
\begin{equation}\label{eq:quad-update}
 \sigma_{t+1}=\beta\sigma_t+\alpha c_t Q_t,\qquad
 x_{t+1}=x_t-\frac{\eta c_t}{\sigma_{t+1}}
 \left(\mathbf z_t^\top Hx_t+\frac{\mu}{2}Q_t\right)\mathbf z_t .
\end{equation}
The term $\mu Q_t/2$ comes from the loss difference. For the linear representation above the projected slope is exact at every $\mu$, so its update always follows Eq.~\eqref{eq:quad-update} with $\mu=0$. At $\mu=\beta=0$ and $\eta=1$ this is exact line search, or noiseless normalized LMS in the coordinates $H^{1/2}x$ \citep{ali2022nlms}.

\begin{theorem}[Directional curvature and EMA]\label{thm:direction}
Let $0\le\beta=1-\alpha\le b_*<1$, $\eta=\lambda\alpha$ with $0<\lambda_0\le\lambda\le1$, and $0<\sigma_0\le C_0\kappa$. Define
\begin{equation}\label{eq:rate-m}
 R_m=
 \begin{cases}
 \displaystyle\frac1{\sqrt\kappa}\int_0^1
 \frac{du}{\sqrt{1+\kappa\beta^2+\kappa\beta u^2}},& m=1,\\[2mm]
 \displaystyle\frac{1+\log(1+\kappa/(1+\kappa\beta))}{\kappa},&m=2,\\[2mm]
 1/\kappa,&m\ge3.
 \end{cases}
\end{equation}
For constants $c,C>0$ depending only on $n,m,b_*,\lambda_0,c_-,c_+,C_0$,
\[
 \mathbb E F(x_T)\le C e^{-cTR_m} F(x_0)+C\mu^2\kappa/R_m .
\]
If $x_0$ is supported on the first $n$ coordinates, then $\mathbb E F(x_T)\ge c e^{-CTR_m}F(x_0)$.
\end{theorem}

For $\mu=0$ the worst-case time to reach a sufficiently small relative error $\varepsilon$ is therefore $\Theta(R_m^{-1}\log(1/\varepsilon))$. With one large eigenvalue, $\kappa\beta=O(1)$ retains the square-root dependence. With two, it gives a logarithmic improvement over fixed stepsizes. The difference reflects how often the direction has a small projection onto the high-curvature subspace.

Equation~\eqref{eq:rate-m} also describes intermediate EMA weights. For $m=1$ and $\beta>0$, evaluating the integral gives
$R_1=(\kappa\sqrt\beta)^{-1}\operatorname{arsinh}\sqrt{\kappa\beta/(1+\kappa\beta^2)}$.
For example, $\beta=\kappa^{-p}$ with $0<p<1$ fixed yields $R_1=\Theta(\kappa^{-1+p/2}\log\kappa)$. For any fixed $\beta>0$, $R_m=\Theta(1/\kappa)$ for all $m$. Our default $\alpha=0.9$ corresponds to $\beta=0.1$ in this regime.

\paragraph{Proof of Theorem~\ref{thm:direction}.}
Put $y_t=H^{1/2}x_t$, $a_t=H^{1/2}\mathbf z_t$, $E_t=\|y_t\|^2$ and $h_t=\sigma_t/(\alpha\kappa)$. Write $Q_t=X_t+\kappa Y_t$, where $X_t\sim\chi_n^2$ and $Y_t\sim\chi_m^2$ are the independent squared lengths of the two blocks of $\mathbf z_t$. Then
\[
 h_{t+1}=\beta h_t+c_tQ_t/\kappa,\qquad
 y_{t+1}=\left(I-\frac{\lambda a_t a_t^\top}{B_t}\right)y_t
          -\frac{\mu\lambda Q_t}{2B_t}a_t,\qquad
 B_t=Q_t+\beta\kappa h_t/c_t .
\]
Given the history, $c_t,X_t,Y_t$, average over the two independent uniform directions within the blocks. The cross term involving $\mu$ vanishes by symmetry, and $\mathbb E[(a_t^\top y_t)^2\mid \mathcal F_t,c_t,X_t,Y_t]$ is the sum of the two block energies weighted by $X_t/n$ and $\kappa Y_t/m$, respectively. The homogeneous update decreases the energy by $\lambda(2-\lambda Q_t/B_t)(a_t^\top y_t)^2/B_t$. Since $B_t\ge Q_t$, the conditional mean energy is at most
\begin{equation}\label{eq:one-step-energy}
 (1-d_t)E_t+\mu^2Q_t/4,\qquad
 d_t=\lambda_0\,\frac{\min\{X_t/n,\kappa Y_t/m\}}{B_t}.
\end{equation}

\emph{Two successive directions.}
Suppose first that $h_t\le H_0$ for a fixed constant $H_0$. At the next step $B_{t+1}\le Q_{t+1}+C(\beta Q_t+\beta^2\kappa)$. Replacing $B_{t+1}$ by this upper bound in $d_{t+1}$ gives a smaller quantity $\bar d$ depending only on the four squared lengths. We show $\mathbb E_t\bar d\ge c R_m$. Restrict to $X_t\le1$ and $1\le X_{t+1}\le2$, an event of constant probability.
\begin{itemize}
\item[$\bullet$] For $m=1$, integrate over $\sqrt{Y_t}=u\in[0,1]$, whose density is bounded below there. Put $D=1+\kappa\beta^2+\kappa\beta u^2$. The event $D/\kappa\le Y_{t+1}\le2D/\kappa$ has probability at least $c\sqrt{D/\kappa}$, since $D/\kappa\le3$. On this event $\bar d\ge c/D$, giving the integral in Eq.~\eqref{eq:rate-m}.
\item[$\bullet$] For $m=2$, restrict to $Y_t\le1$. On $1/\kappa\le Y_{t+1}\le2$ the density is bounded below and $\bar d\ge c/(1+\kappa\beta+\kappa Y_{t+1})$. Integrating yields a lower bound of order $R_2$.
\item[$\bullet$] For $m\ge3$, taking both $Y_t,Y_{t+1}\in[1,2]$ gives $\bar d\ge c/\kappa$.
\end{itemize}

\emph{Averaging over the EMA history.}
The energy and the incoming EMA are dependent. Use $V_t=(1+u h_t)E_t$ with $u=c_0R_m$ for a small constant $c_0>0$. We have $h_{t+2}\le J=\beta^2h_t+c_+(\beta Q_t+Q_{t+1})/\kappa$. Since $J$ only uses the squared lengths and the incoming history, we may bound the weight by $1+uJ$ before averaging the orientations. Applying Eq.~\eqref{eq:one-step-energy} twice gives
\begin{align*}
 \mathbb E_t V_{t+2}
 &\le \big(1+u\beta^2h_t+C_1u-cR_m\mathbf 1_{\{h_t\le H_0\}}\big)E_t\\
 &\quad + C\mu^2\kappa(1+u h_t).
\end{align*}
Indeed the first homogeneous step is nonexpansive, $(1+uJ)\bar d\ge\bar d$, and $\mathbb E Q_t^j\le C\kappa^j$ for $j=1,2$. Choose $H_0$ so that $(1-b_*^2)H_0>2C_1+1$, then fix the resulting $c$ in the two-step bound. For $h_t>H_0$ the decrease in the weight alone is at least $u(1-b_*^2)h_t/2$. For $h_t\le H_0$ take $c_0$ small enough that $C_1u\le cR_m/2$. In both cases the homogeneous term is at most $(1-c'R_m)V_t$ for some $c'>0$. The recursion for $h_t$ gives $\sup_t\mathbb E h_t\le C$. Taking expectations and iterating over pairs of steps proves the upper bound, using Eq.~\eqref{eq:one-step-energy} for an extra step when $T$ is odd.

\emph{Matching the rate.}
For the lower bound retain only the first block of $y_t$. Conditional on all the squared lengths and batch multipliers, cross terms from the second block and from the forward difference vanish after averaging the current orientations. On the first block the homogeneous map has smallest singular value at least $1-X_t/B_t$. For $t\ge2$,
\[
 1-\frac{X_t}{B_t}\ge
 \left(1+\frac{C X_t}{\kappa(Y_t+\beta Y_{t-1}+\beta^2 Y_{t-2})}\right)^{-1}.
\]
This follows by retaining the two most recent terms of $h_t$ and using $c_-/c_t\ge c_-/c_+$. For the first two steps use $Y_t$ alone. Iteration gives a product of the squared factors on the right as a lower bound on the fraction of the initial first-block energy retained in conditional expectation. Apply Jensen's inequality to the exponential of the sum of their logarithms. For the first two steps the expected logarithms tend to zero as $\kappa\to\infty$ by dominated convergence, using the integrable bound $\log(1+C X_t/Y_t)$. By concavity in $X_t$, it remains to show, for independent copies $Y,Y',Y''$ of $Y_t$,
\[
 I=\mathbb E\log\left(1+\frac{Cn}{\kappa(Y+\beta Y'+\beta^2Y'')}\right)\le C'R_m .
\]
Write $A=\kappa\beta$ and $D=\kappa\beta^2$. Using $\log(1+a/b)=\int_0^\infty (1-e^{-at})e^{-bt}\,dt/t$ and the chi-squared Laplace transform,
\[
 I\le C\int_0^\infty
 \frac{\min\{1,1/t\}\,dt}{[(1+\kappa t)(1+A t)(1+D t)]^{m/2}}.
\]
For $m\ge3$, keeping only the first factor gives $O(1/\kappa)$. For $m=2$ the tail above one is $O(1/\kappa)$, and integrating the reciprocal of the first two factors on $[0,1]$ gives $\log((1+\kappa)/(1+A))/(\kappa-A)\le C R_2$. For $m=1$, the same tail is $O(1/\sqrt{\kappa(1+A)})$. Setting $t=r^2$ on $[0,1]$ bounds the rest by
\[
 \frac{C}{\sqrt\kappa}\int_0^1\frac{dr}{\sqrt{1+A r^2}\sqrt{1+D r^2}} .
\]
For $D\le1$ this is at most $C R_1$. For $D>1$ split at $r=(1+D)^{-1/2}$. On the first interval use $u=r\sqrt{1+D}$ and discard the second square root. On the second interval the integrand is at most $1/(\sqrt{AD}\,r^2)$, contributing $O(1/\sqrt A)$ inside the prefactor. Since $A\ge D>1$, both contributions are bounded by $C R_1$ after scaling. This proves the lower bound.\hfill\BlackBox

\paragraph{Comparison with the best fixed stepsize.}
Use $c_t=1$ and $\mu=0$ for all comparisons below. For $x^+=x-\gamma\mathbf z\mathbf z^\top Hx$, the Gaussian fourth moment gives the expected energy multiplier for an initial eigendirection of eigenvalue $a$ as
\begin{equation}\label{eq:multiplier}
 P_a(\gamma)=1-2a\gamma+a(\trace H+2a)\gamma^2 .
\end{equation}
For a general initial point, the multipliers are averaged with weights proportional to the two block energies. Taking $\gamma=1/(\trace H+2\kappa)$ therefore gives a contraction by a factor at most $1-1/(\trace H+2\kappa)$. Conversely, for a coordinate in the $\kappa$-eigenspace, its conditional second moment after one update is at least its current square times $1-2\kappa\gamma+3\kappa^2\gamma^2$ at each step. Convergence from every initialization requires $0<\gamma<2/(3\kappa)$. The expected energy in the first block retains at least a factor $1-2\gamma$ per step. Thus the optimal fixed stepsize has worst-case complexity $\Theta(\kappa\log(1/\varepsilon))$ as $\kappa$ grows.

\subsection{Matching the Stepsize to the Direction}\label{app:replay}

We can separate the effect of the stepsize sequence from that of matching each stepsize to the current direction. For the full loss ($c_t=1$, $\mu=0$), use an independent sequence of directions $\widetilde{\mathbf z}_t$ to generate the EMA, starting from $\widetilde\sigma_0=\sigma_0$. The update uses the original directions,
\[
 \widetilde\sigma_{t+1}=\beta\widetilde\sigma_t+\alpha\widetilde Q_t,\qquad
 \widetilde Q_t=\widetilde{\mathbf z}_t^\top H\widetilde{\mathbf z}_t,\qquad
 x_{t+1}=x_t-\gamma_t\mathbf z_t\mathbf z_t^\top Hx_t,\qquad
 \gamma_t=\frac{\alpha g}{\widetilde\sigma_{t+1}}.
\]
At $g=\lambda$ this independent replay preserves the joint distribution of the entire sequence of effective stepsizes in Eq.~\eqref{eq:quad-update}. For a fair comparison we allow a separate choice of the overall scale $g>0$ for replay.

\begin{proposition}\label{prop:replay}
Let $n+m>4$, $\kappa\beta\le A$ for a fixed $A$, and $J_j=\mathbb E Q_t^{-j}$ for $j=1,2$. Initialize the EMA as in Theorem~\ref{thm:direction}. Among scales $g$ giving convergence in expected loss from every starting point, the optimal worst-case iteration count for independent replay to reach a sufficiently small relative error $\varepsilon$ is
\[
 \Theta\left(\kappa\,\frac{J_2}{J_1^2}\log(1/\varepsilon)\right).
\]
For $m=1$, matching the curvature to the direction improves the dependence on $\kappa$ from $\kappa^{3/2}$ for optimally scaled replay to $\sqrt\kappa$.
\end{proposition}
\noindent\textbf{Proof.}
Let $\delta_t=\beta\widetilde\sigma_t/\alpha$ and $J_j(v)=\mathbb E(v+Q_t)^{-j}$. For $j=1,2$ and $0\le v\le D$ with $D$ fixed, $J_j(v)\asymp J_j$ uniformly in $\kappa$. Indeed,
\[
 J_j(v)=\frac{1}{\Gamma(j)}\int_0^\infty t^{j-1}e^{-vt}(1+2t)^{-n/2}(1+2\kappa t)^{-m/2}\,dt .
\]
The integral up to one is comparable to that for $v=0$ and is at least $c\kappa^{-m/2}$. The tail is $O(\kappa^{-m/2})$ since $n+m>4$. For $m=1$, splitting at $1/\kappa$ and one gives $J_1,J_2\asymp\kappa^{-1/2}$.

Condition on the replay sequence and average over the actual directions. Let $l_t,j_t$ be the resulting expected squared norms of the first and second blocks of $y_t$. Expanding the squared norms and using Gaussian fourth moments yields
\[
 \begin{pmatrix}l_{t+1}\\ j_{t+1}\end{pmatrix}=
 \begin{pmatrix}
 1-2\gamma_t+(n+2)\gamma_t^2 & n\kappa\gamma_t^2\\
 m\kappa\gamma_t^2 & 1-2\kappa\gamma_t+(m+2)\kappa^2\gamma_t^2
 \end{pmatrix}
 \begin{pmatrix}l_t\\ j_t\end{pmatrix}.
\]
All entries are nonnegative. In particular $j_t\ge j_0W_t$, where
\[
 W_0=1,\quad W_{t+1}=W_t R_t,\quad
 R_t=1-2\kappa\gamma_t+(m+2)\kappa^2\gamma_t^2\ge2/3 .
\]
To bound the history under this weighting, write $M_t=\mathbb E[W_t\widetilde\sigma_t]/\mathbb E W_t$. Under the probability measure proportional to $W_t$, the new $\widetilde Q_t$ still has mean $\trace H$. Also $\max(1,R_t)$ is nonincreasing in $\widetilde\sigma_{t+1}$, so its covariance with $\widetilde\sigma_{t+1}$ is nonpositive. Using $R_t\le\max(1,R_t)\le3R_t/2$ gives
\[
 M_{t+1}\le\tfrac32(\beta M_t+\alpha\trace H).
\]
Thus $M_t\le C\kappa$ for sufficiently large $\kappa$. Since $\kappa\beta\le A$, at least half of the weight lies on $\delta_t\le D$ for a sufficiently large constant $D$. Averaging $R_t$ over the new draw, using $\gamma_t=g/(\delta_t+\widetilde Q_t)$, yields
\[
 \mathbb E W_{t+1}\ge
 (1-2\kappa gJ_1+c\kappa^2g^2 J_2)\mathbb E W_t .
\]
Consequently convergence requires $g\le C J_1/(\kappa J_2)$. The first block retains at least a factor $1-2gJ_1$ in expectation per step, which gives the claimed lower bound since $J_1^2\le J_2$.

For the upper bound take $g=c J_1/(\kappa J_2)$ with $c$ sufficiently small. For $v>0$ the derivative of $J_2(v)/J_1(v)$ has the sign of $J_2(v)^2-2J_1(v)J_3(v)\le0$ by Cauchy--Schwarz. Thus the ratio is bounded above by $J_2/J_1$ by continuity at zero. Averaging Eq.~\eqref{eq:multiplier} over the new replay direction then gives a multiplier at most $1-a gJ_1(\delta_t)$ for each block. Let $U_t=l_t+j_t$. The column sums above are $P_1(\gamma_t),P_\kappa(\gamma_t)$, so the conditional mean of $U_{t+1}$ given the past replay draws is at most $(1-gJ_1(\delta_t))U_t$. We have $U_{t+1}\ge2U_t/3$ since $P_a\ge2/3$. Also
\[
 P_a(\gamma_t)\le 1+C\kappa^2g^2/\widetilde Q_t^2,\qquad
 \mathbb E[\widetilde Q_t U_{t+1}]\le C\kappa\,\mathbb E U_t ,
\]
using $\mathbb E Q_t^{-1}\le(\mathbb E Q_t)J_2$ and $\kappa^2g^2 J_2\le C$. Hence $N_t=\mathbb E[U_t\widetilde\sigma_t]/\mathbb E U_t$ for a nonzero start satisfies $N_{t+1}\le\tfrac32(\beta N_t+C\kappa)$, by the conditional multiplier bound. Again at least half of the energy weight lies on $\delta_t\le D'$ for a constant $D'$. We conclude that $\mathbb E U_{t+1}\le(1-c'gJ_1)\mathbb E U_t$, as required.
\hfill\BlackBox

The ratio $J_2/J_1^2$ equals one plus the squared coefficient of variation of $1/Q_t$. In replay, a large stepsize can coincide with high curvature along the actual update direction. In GaNsZO, the current term in $\sigma_{t+1}$ limits the stepsize precisely on these directions.
\section{Curvature for Single-Token Candidates} \label{appendix: more discussions}

For SST-2, RTE, CB, BoolQ, WSC, WiC and MultiRC, the training loss applies cross-entropy to the mean log probability of each candidate. In the templates used here the candidates for a question share a prefix and each contributes one scored token. The causal model therefore predicts them from a common hidden state. For candidate IDs $Y$ and correct answer $y_*$, the vocabulary log normalizer cancels. Writing $\pi=\operatorname{softmax}(u_Y)$ and $v=W_t\Delta\mathbf o_t$ at the prediction position gives
\[
 L_i=-u_{y_*}+\log\sum_{y\in Y}e^{u_y},\qquad
 \hat\sigma_{h,i}=\sum_{y\in Y}\pi_y v_y^2-
       \left(\sum_{y\in Y}\pi_y v_y\right)^2\ge0 .
\]
This variance formula holds for finite differences along the common-prefix subspace. It requires no convexity of the loss in independently varied candidate representations. For ordinary token cross-entropy the same formula uses the whole vocabulary. Nonnegative estimates preserve a positive EMA from a positive initial value when $\alpha<1$ in exact arithmetic. For $\alpha=1$ each estimate must be strictly positive.

The direct output derivative for a question is supported on rows $Y$ of $W$. For untied heads these rows have no effect on $h_+$. With tied embeddings the same holds when none of their token IDs occurs in the prefix. In these cases, conditioning on the other perturbations leaves $R_Y$ from Appendix~\ref{app:readout} centered with covariance $\|h_+\|^2 I$ for independent standard Gaussian entries and a bias-free head. Taking expectations in the two differences gives
\[
 \mathbb E_{Z_Y}[\phi_u-\phi_h]=0,\qquad
 \mathbb E_{Z_Y}[\hat\sigma_{u,i}-\hat\sigma_{h,i}]
 =\|h_+\|^2(1-\|\pi\|^2).
\]
The second identity follows by taking the trace of $\operatorname{diag}(\pi)-\pi\pi^\top$. The first concerns slopes before multiplying by the direction and dividing by the denominator.

For OPT, take $P$ in Appendix~\ref{app:batch} to select the two or three candidate rows for the task. Only a prefix containing one of these IDs can give $Pf_i\ne0$ or $PQ_i\ne0$. For example, among 1,024 training prefixes per sampling seed $(0,42,2026)$ the numbers containing a candidate ID were $(2,7,9)$ on SST-2 and $(60,46,46)$ on MultiRC. We match token IDs before the scored answer. The counts measure prefix overlap. They give no bound on the magnitude of the direct output gradient.

\setlength{\bibsep}{4pt plus 1pt minus 1pt}
\bibliography{references}
\end{document}